\documentclass[letterpaper]{article}
\usepackage[preprint]{aaai2027}
\copyrighttext{Preprint. Accepted to the 41st AAAI Conference on Artificial Intelligence (AAAI-27).}
\usepackage[hyphens]{url}
\usepackage{graphicx}
\usepackage{natbib}
\usepackage{caption}
\usepackage{amsmath}
\usepackage{amssymb}
\usepackage{amsthm}
\usepackage{booktabs}
\usepackage{multirow}
\usepackage{algorithm}
\usepackage{algorithmic}
\usepackage{subfig}
\usepackage{colortbl}
\usepackage{bm}
\usepackage{newfloat}
\usepackage{listings}
\usepackage{float}
\DeclareCaptionStyle{ruled}{labelfont=normalfont,labelsep=colon,strut=off}
\floatstyle{ruled}
\newfloat{listing}{tb}{lst}{}
\floatname{listing}{Listing}
\definecolor{mygray}{gray}{.9}

\newtheorem{theorem}{Theorem}
\theoremstyle{remark}
\newtheorem*{remark}{Remark}

\newcommand{\method}{\textsc{FedMADS}}
\newcommand{\KL}{D_{\mathrm{KL}}}
\newcommand{\softmax}{\operatorname{softmax}}

\title{Dual-Space Discrepancy Sampling for Explainable Federated Active Learning}
\author{
    Ying-Peng Tang\textsuperscript{\rm 1},
    Chao Ren\textsuperscript{\rm 2},
    Xiaoli Tang\textsuperscript{\rm 1}\corresponding,
    Zhuang Qi\textsuperscript{\rm 3}\corresponding,\\
    Zengxiang Li\textsuperscript{\rm 4},
    Han Yu\textsuperscript{\rm 1},
    Xiaoxiao Li\textsuperscript{\rm 5}
}
\affiliations{
    \textsuperscript{\rm 1}Nanyang Technological University, Singapore\quad
    \textsuperscript{\rm 3}Shandong University, China\\
    \textsuperscript{\rm 2}Aerospace Information Research Institute, Chinese Academy of Sciences, China\\
    \textsuperscript{\rm 4}SingHealth Duke-NUS AI in Medicine Institute, Singapore\quad
    \textsuperscript{\rm 5}University of British Columbia, Canada\\
    \{yingpeng.tang, xiaoli.tang, han.yu\}@ntu.edu.sg, renchao@aircas.ac.cn, z\_qi@mail.sdu.edu.cn,\\
    shawn.li.zx@singhealth.com.sg, xiaoxiao.li@ece.ubc.ca
}

\begin{document}
\maketitle

\begin{abstract}
Rule-based explainable federated learning exposes a collaborative model's decision process through two complementary channels: the latent representation from which explanations are constructed and the predictive distribution that determines classification. Its reliance on costly, decentralized annotations, however, limits deployment. Federated active learning reduces label demand, but existing criteria typically emphasize predictive uncertainty and overlook the semantic representation underlying rule construction. These channels capture distinct deficiencies: predictive uncertainty can miss explanation-relevant discrepancies, whereas latent discrepancy can miss disagreement in final decisions. We therefore introduce Federated Model-Aware Discrepancy Sampling (\method), which jointly compares local and global models in both channels to identify unresolved client-federation discrepancies. An information-bottleneck decomposition motivates an acquisition score combining latent Kullback-Leibler divergence with predictive cross-entropy. We prove that the observable top-$b$ batch achieves a conditional-score value within an explicit gap of the oracle and matches the oracle batch under a score-margin condition. Experiments on six explainable federated learning benchmarks show that \method{} improves model accuracy with fewer queries, achieves the highest checkpoint mean in 11 of 12 rule-oriented IID comparisons, and improves rule-level performance under Dirichlet label skew. 
\end{abstract}

\section{Introduction}
\label{sec:introduction}

Federated learning (FL) allows multiple clients to train a shared model while raw records remain local \citep{mcmahan2017communication,yang2019federated}, yet labels must still be acquired locally. Under a limited annotation budget, each client must select examples that improve both its local model and the aggregated global model. Active Learning (AL) \citep{settles2009active} has emerged as a promising strategy to reduce labeling costs by selectively querying labels for the most informative unlabeled data points. It has been well studied in various machine learning tasks. In recent years, many studies have attempted to integrate AL with FL, known as Federated Active Learning (FAL) \citep{wu2022federated,ZhangQLX23,zong2026fairfal}.

To improve interpretability, rule-based explainable federated learning (XFL) methods \citep{koh2020concept,barbiero2022entropy,zhang2024lr} extract logic rules from an intermediate semantic representation while predicting from the final distribution. However, decentralized label scarcity limits rule quality, and existing FAL criteria emphasize predictive uncertainty while ignoring the rule-generating channel. Confident predictions can hide divergent client-federation concept representations, whereas latent shifts alone can miss ambiguity at the decision boundary.

We model rule-based XFL dynamics through the information bottleneck (IB) principle \citep{physics-0004057,alemi2017deep}, where the encoder compresses inputs into rule-supporting latent codes and the decoder preserves label information. An informative query should expose unreconciled client-federation knowledge in either channel. We therefore propose Federated Model-Aware Discrepancy Sampling (\method). For client $i$ with input $X$, label $Y$, representation $Z$, encoder parameters $\theta_i$, mutual information $I_{\theta_i}(\cdot;\cdot)$, and trade-off $\beta\geq0$, the IB objective is
\[
\mathcal{L}_{\mathrm{IB},i}(\theta_i)
=
I_{\theta_i}(X;Z)
-
\beta I_{\theta_i}(Z;Y).
\]
\method{} combines the Kullback-Leibler (KL) divergence between normalized latent profiles with the cross-entropy between predictive distributions across local and global checkpoints, accounting for latent mismatch, local uncertainty, and predictive disagreement.\footnote{This version includes complete proofs and additional experimental details in the appendices.} Our main contributions are:
\begin{itemize}
    \item We formulate rule-based XFL via the IB principle and derive a dual-space acquisition score over latent profiles and predictive outputs without extra client-server messages.
    \item We prove a finite-sample bound showing that the top-$b$ batch incurs at most twice a sensitivity radius in average oracle score regret and matches the oracle batch under a margin condition.
    \item We validate \method{} on six XFL benchmarks under IID and Dirichlet label-skew ($\alpha=0.1$) partitions across model accuracy, rule accuracy, and rule fidelity.
\end{itemize} 

\section{Related Work}
\label{sec:related}

\subsection{Federated Active Learning}

Federated active learning couples query decisions on private client pools with a shared model that changes after aggregation. Methods differ in both how they define informativeness and how they use information from local and global checkpoints. Local uncertainty strategies query examples where a client model is least confident, while representative strategies seek pool coverage \citep{settles2009active,sener2018active}. LoGo incorporates inter-class diversity into federated querying \citep{KimBSY23}. FedAL and KSAS combine local and global predictions \citep{deng2022fedal,cao2023knowledge}, and FEAL models uncertainty under medical-image domain shifts \citep{chen2024feal}. Each directly consults the global model during client selection.

Recent FAL studies focus on heterogeneity, communication cost, and semi-supervision. FALE performs one-shot, heterogeneity-aware selection for federated regression through leverage scores and federated singular value decomposition \citep{tang2025fale}. FAST uses foundation models in a two-pass procedure to reduce the sampling and training communication of iterative FAL \citep{li2025fast}. FSSAL combines class-aware annotation with federated semi-supervised learning for medical image classification \citep{xue2026fssal}. Related sample-selection ideas also arise in federated class-incremental and continual learning, where exemplar replay relies on global class-balanced replay \citep{qi2026class}, cross-view Lewis weight fusion for importance estimation \citep{qi2026crossview}, and geometry-aware representation correction under dynamic heterogeneity \citep{Qi_2026_CVPR}. Unlike replay methods that retain or schedule already labeled exemplars to prevent forgetting, \method{} scores unlabeled candidates before annotation to improve both prediction and rule extraction.

\subsection{Explainable Federated Learning and Information Bottlenecks}

Explainable FL aims to make collaborative models more transparent without requiring the server to access raw client examples. Centralized concept bottleneck and entropy-based logic models obtain predictions through human-interpretable concepts or rules \citep{koh2020concept,barbiero2022entropy}. LR-XFL adapts this idea to FL by constructing local logic rules and aggregating both rules and model updates at the server \citep{zhang2024lr}. Its latent representation directly supports the rules used to explain predictions.

More broadly, heterogeneous FL methods often align intermediate representations and classifiers across clients. Subspace-constrained updates and geometry-aware subspace perturbations regulate client trajectories and estimate feature- and parameter-space contributions \citep{zhang2025subspace,zhanggeometry}, while coupled tensor train decomposition extracts compact shared factors across distributed multimodal features \citep{zhang2026coupled}. Other methods address feature-classifier mismatch via prompt-driven feature transformation \citep{wu2026tackling} or preserve cross-class semantic structure using textual semantics-powered prototypes \citep{wu2026enhancing}. Whereas these methods modify federated training or aggregation on labeled data, \method{} uses local-global discrepancy across both semantic representations and predictive outputs to guide label acquisition.

The IB principle characterizes a useful representation as one that compresses the input while retaining information relevant to the target \citep{physics-0004057}. Variational formulations make this view usable with neural representations \citep{alemi2017deep}, although the interpretation of IB quantities in deep networks depends on the modeling assumptions and estimators \citep{kawaguchi2023does}. IB-inspired objectives have also been used in federated representation learning and feature distillation \citep{uddin2022federated,yang2023fedfed}. In \method{}, IB provides the principle for separating latent mismatch from predictive mismatch; the local-global model pair supplies the federated reference used to evaluate both.

\section{Methodology}
\label{sec:method}

\subsection{Problem Setting and Federated Schedule}
\label{sec:problem}

We consider horizontal pool-based FAL with $K$ clients that share a feature space $\mathcal{X}$, a label space $\mathcal{Y}=\{1,\ldots,C\}$ with $C$ classes, and the same model architecture. The training data are partitioned arbitrarily across clients. At acquisition round $t$, client $i\in\{1,\ldots,K\}$ holds a labeled set $\mathcal{L}_i^t\subseteq\mathcal{X}\times\mathcal{Y}$ and a finite unlabeled pool $\mathcal{U}_i^t\subseteq\mathcal{X}$. A local oracle provides labels for $b$ queried candidates per round. Raw candidates, labels, and acquisition scores remain at the client.

\begin{figure}[t]
    \centering
    \includegraphics[width=\linewidth]{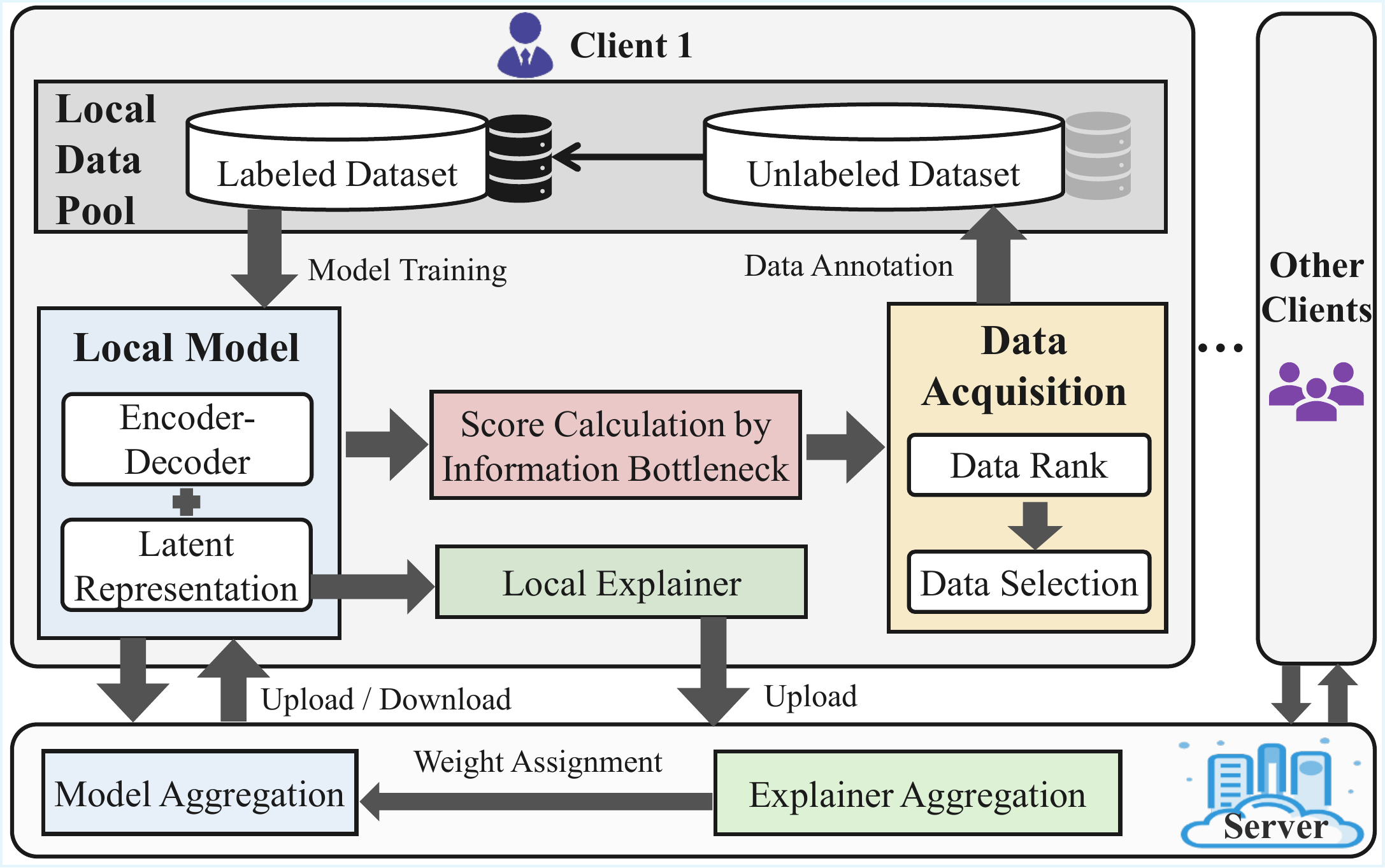}
    \caption{The \method{} workflow. Each client keeps its labeled and unlabeled pools local, compares fixed local and global checkpoints to rank candidates, obtains labels from a local oracle, and then follows the standard local-training and server-aggregation procedure. Acquisition introduces no additional client-server messages beyond those of the underlying XFL method.}
    \label{fig:framework}
\end{figure}

Before the first scored round, the base XFL procedure is warm-started on each client's initial labeled set. At round $t$, client $i$ retains its most recent local checkpoint $f_i^t$ and receives the global checkpoint $f_g^t$ produced by the previous aggregation. 
After data selection and the oracle labels the selected examples, the client performs one standard XFL local update and sends the usual model and explainer information to the server. The server then aggregates the client updates. Figure~\ref{fig:framework} summarizes the round.

\subsection{From Information Bottleneck to Federated Discrepancy}
\label{sec:ib_acquisition}

We employ LR-XFL \citep{zhang2024lr}, a rule-based encoder-decoder XFL model. Its \texttt{EntropyLinear} layer maps weighted input concepts to class-specific hidden responses before \texttt{LeakyReLU}, while its concept mask selects input concepts for rule extraction. More generally, \method{} applies to encoder-decoder XFL backbones whose intermediate representations have aligned coordinates across local and global checkpoints and participate in explanation construction.

We model the learning dynamics of this XFL framework through the IB principle, which asks the representation to compress the input while retaining target-relevant information. This matches the acquisition goal: a useful label should resolve a deficiency in either representation compression or label prediction. 

We first make the IB model explicit for a fixed client $i$. Let the feature and label random variables satisfy $(X,Y)\sim P_i$ on $\mathcal{X}\times\mathcal{Y}$, let $\theta_i$ denote the local encoder parameters, and let $r_{\theta_i}(Z\mid X)$ be a stochastic encoder over the finite codebook $\mathcal{Z}=\{1,\ldots,M\}$. Together, the client distribution and encoder induce
\begin{equation}
P_{\theta_i}(x,y,z)
=
P_i(x,y)r_{\theta_i}(z\mid x).
\label{eq:induced_joint}
\end{equation}
This factorization formalizes the Markov chain $Y\to X\to Z$, expressed as $P_{\theta_i}(z\mid x,y)=r_{\theta_i}(z\mid x)$, requiring only that $Z$ be generated from $X$.
The IB objective then balances the two roles of the representation. For $\beta\geq0$, write $I_{\theta_i}(A;B)$ for the mutual information between random variables $A$ and $B$ under $P_{\theta_i}$. The objective is
\begin{equation}
\mathcal{L}_{\mathrm{IB},i}(\theta_i)
=
I_{\theta_i}(X;Z)
-
\beta I_{\theta_i}(Z;Y),
\label{eq:ib_objective}
\end{equation}
where $\beta$ controls the importance of retaining label information. The first term penalizes information about $X$ carried by $Z$, thereby favoring compression, whereas the second rewards information about $Y$ preserved in $Z$. To derive the selection criteria, we introduce strictly positive reference conditionals $v_i(z\mid x)$ for the latent channel and $w_i(y\mid z)$ for the predictive channel, together with the cross-entropies
\begin{align}
H_{r,v}(Z\mid X)
&=
-\mathbb{E}_{P_i(X)r_{\theta_i}(Z\mid X)}
  \log v_i(Z\mid X),
\label{eq:latent_conditional_ce}\\
H_{P,w}(Y\mid Z)
&=
-\mathbb{E}_{P_{\theta_i}(Y,Z)}
  \log w_i(Y\mid Z).
\label{eq:label_conditional_ce}
\end{align}
These references provide the bridge from an information-theoretic objective to cross-model discrepancy. Let $H_{\theta_i}(Z)$ denote the Shannon entropy of the $Z$-marginal under $P_{\theta_i}$, and let $H_{P_i}(Y)$ denote the Shannon entropy of the $Y$-marginal under $P_i$. Adding and subtracting the reference log-probabilities gives the exact identities
\begin{align}
I_{\theta_i}(X;Z)
={}&
\mathbb{E}_{P_i(X)}
\KL\!\left(
r_{\theta_i}(Z\mid X)
\middle\|
v_i(Z\mid X)
\right)
\notag\\
&-H_{r,v}(Z\mid X)
+H_{\theta_i}(Z),
\label{eq:ixz_decomposition}\\
I_{\theta_i}(Z;Y)
={}&
\mathbb{E}_{P_{\theta_i}(Z)}
\KL\!\left(
P_{\theta_i}(Y\mid Z)
\middle\|
w_i(Y\mid Z)
\right)
\notag\\
&-H_{P,w}(Y\mid Z)
+H_{P_i}(Y).
\label{eq:izy_decomposition}
\end{align}
These identities separate representation compression into a latent-reference KL term and label retention into a predictive cross-entropy term while preserving exact equality. Substituting both into Equation~\eqref{eq:ib_objective} yields:
\begin{align}
\mathcal{L}_{\mathrm{IB},i}(\theta_i)
={}&
\mathbb{E}_{P_i(X)}
\KL\!\left(
r_{\theta_i}(Z\mid X)
\middle\|
v_i(Z\mid X)
\right)
\notag\\
&-H_{r,v}(Z\mid X)
+H_{\theta_i}(Z)
\notag\\
&-
\beta\mathbb{E}_{P_{\theta_i}(Z)}
\KL\!\left(
P_{\theta_i}(Y\mid Z)
\middle\|
w_i(Y\mid Z)
\right)
\notag\\
&+\beta H_{P,w}(Y\mid Z)
-\beta H_{P_i}(Y).
\label{eq:ib_exact_decomposition}
\end{align}
We next isolate an upper bound. Because $Z$ is categorical, $H_{\theta_i}(Z)\leq\log M$. Moreover, $H_{r,v}(Z\mid X)\geq0$ and KL divergence is nonnegative; with $\beta\geq0$, the terms $-H_{r,v}(Z\mid X)$ and $-\beta\mathbb{E}_{P_{\theta_i}(Z)}\KL(P_{\theta_i}(Y\mid Z)\|w_i(Y\mid Z))$ can therefore be discarded. Consequently,
\begin{align}
\mathcal{L}_{\mathrm{IB},i}(\theta_i)
\leq{}&
\mathbb{E}_{P_i(X)}
\KL\!\left(
r_{\theta_i}(Z\mid X)
\middle\|
v_i(Z\mid X)
\right)
\notag\\
&+\beta H_{P,w}(Y\mid Z)
+\log M
-\beta H_{P_i}(Y).
\label{eq:ib_upper_bound}
\end{align}
Equation~\eqref{eq:ib_upper_bound} bounds the IB objective by a latent-reference KL term and a predictive cross-entropy term up to candidate-independent constants $\log M$ and $-\beta H_{P_i}(Y)$. Large values in either term therefore indicate candidates poorly reconciled with the references.

\subsection{The Local-Global Acquisition Score}
\label{sec:acquisition_score}

The IB bound identifies the two discrepancies to compare. Next, we specify how to compute them from the XFL checkpoints. At communication round $t$, the retained local model represents client-specific evidence, while the downloaded global model represents evidence aggregated across the federation. Both are evaluated without updating their parameters during acquisition.

We start from the representation channel. In LR-XFL, the \texttt{EntropyLinear} output before \texttt{LeakyReLU} has shape $[N,C,d]$ for batch size $N$, $C$ classes, and hidden width $d$; flattening across classes and hidden units yields $h_i^t(x),h_g^t(x)\in\mathbb{R}^{M}$ with $M=Cd$ for candidate $x$ from the retained local and global checkpoints. Because their architectures and latent coordinates are aligned by the federated training procedure, applying softmax maps both vectors to the same probability simplex:
\begin{equation}
\begin{aligned}
r_i^t(\cdot\mid x)
&=
\softmax\!\left(h_i^t(x)\right),\\
r_g^t(\cdot\mid x)
&=
\softmax\!\left(h_g^t(x)\right).
\end{aligned}
\label{eq:latent_profiles}
\end{equation}
These coordinatewise distributions provide a strictly positive, normalized representation on which KL divergence is well defined. They are used to compare aligned internal profiles. A large latent discrepancy indicates that the client and federation assign different relative importance to the internal coordinates supporting the rule representation.

We next turn to the predictive channel. Let $a_i^t(x),a_g^t(x)\in\mathbb{R}^{C}$ denote the final logits. Their softmax outputs
\begin{equation}
\begin{aligned}
\pi_i^t(\cdot\mid x)
&=
\softmax\!\left(a_i^t(x)\right),\\
\pi_g^t(\cdot\mid x)
&=
\softmax\!\left(a_g^t(x)\right).
\end{aligned}
\label{eq:predictive_distributions}
\end{equation}
represent the current local and federation beliefs over the $C$ classes. For categorical distributions $u$ and $v$ on the same finite support, we use natural logarithms and define
\begin{equation}
\begin{aligned}
\KL(u\|v)
&=
\sum_j u_j\log\frac{u_j}{v_j},\\
H(u)
=
-\sum_j u_j\log u_j,& \quad H(u,v)=
-\sum_j u_j\log v_j.
\end{aligned}
\label{eq:kl_ce_definitions}
\end{equation}
Here $j$ indexes the common finite support of $u$ and $v$.

To turn Equation~\eqref{eq:ib_upper_bound} into a candidate-level ranking signal, we replace its unobservable expectations with frozen checkpoint evaluations. In the latent channel, we set $r_{\theta_i}(\cdot\mid x)=r_i^t(\cdot\mid x)$ and $v_i(\cdot\mid x)=r_g^t(\cdot\mid x)$. In the predictive channel, since the label and conditional law $P_i(Y\mid X=x)$ are unavailable at scoring time, we use the frozen local belief $\pi_i^t(\cdot\mid x)$ as a client-side proxy for $P_i(Y\mid X=x)$ and the global belief $\pi_g^t(\cdot\mid x)$ as the federated reference. Writing $p_x^t=\pi_i^t(\cdot\mid x)$ and $q_x^t=\pi_g^t(\cdot\mid x)$ gives
\begin{equation}
\begin{aligned}
H\!\left(p_x^t,q_x^t\right)
&=
\mathbb{E}_{\widetilde{Y}\sim p_x^t}
\left[-\log q_x^t(\widetilde{Y})\right]
\\
&=
H\!\left(p_x^t\right)
+
\KL\!\left(
p_x^t
\middle\|
q_x^t
\right).
\end{aligned}
\label{eq:score_decomposition}
\end{equation}
This cross-entropy equals the global checkpoint's expected log loss under the local belief and separates local uncertainty from local-global predictive mismatch, retaining both reasons an unlabeled candidate may warrant annotation. Because $\pi_i^t(\cdot\mid x)$ approximates the unknown conditional $P_i(Y\mid X=x)$, Theorem~\ref{thm:plugin_ranking_robustness} bounds how this plug-in error affects batch selection. Combining both channels yields the implemented score
\begin{equation}
\begin{aligned}
s_{\mathrm{impl},i}^t(x)
&={}
\KL\!\left(
r_i^t(\cdot\mid x)
\middle\|
r_g^t(\cdot\mid x)
\right)
\\
&+
\beta H\!\left(
\pi_i^t(\cdot\mid x),
\pi_g^t(\cdot\mid x)
\right).
\end{aligned}
\label{eq:ib_plugin_score}
\end{equation}
Here the latent KL term adopts the local-to-global direction, matching the predictive cross-entropy in which the local belief weights global surprisal.

Having defined the candidate utility, the remaining step is to allocate the local query budget. The models remain fixed during querying, so the scores do not change while a batch is formed. For client pool $\mathcal{U}_i^t$ and per-client budget $b$, we select
\begin{equation}
\widehat{\mathcal{Q}}_i^t
\in
\underset{
\mathcal{Q}\subseteq\mathcal{U}_i^t,\,
|\mathcal{Q}|=b
}{\operatorname*{arg\,max}}
\frac{1}{b}
\sum_{x\in\mathcal{Q}}
s_{\mathrm{impl},i}^t(x).
\label{eq:batch_acquisition}
\end{equation}
Because the objective is additive and $b$ is fixed, its optimizer is simply the set of the $b$ largest individual scores. 
An end-to-end procedure of the proposed \method{} is summarized in Algorithm~\ref{alg:fedmads}.

\begin{algorithm}[t]
\caption{\method{}}
\label{alg:fedmads}
\begin{algorithmic}[1]
\REQUIRE Initial sets $\{\mathcal{L}_i^0,\mathcal{U}_i^0\}_{i=1}^{K}$ and warm-started checkpoints $\{f_i^0\}_{i=1}^{K}$, $f_g^0$
\REQUIRE Number of acquisition rounds $T$, per-client budget $b$, and trade-off $\beta\geq0$
\FOR{acquisition round $t=0,\ldots,T-1$}
    \STATE Server broadcasts $f_g^t$; each client retains $f_i^t$
    \FOR{client $i=1,\ldots,K$ in parallel}
        \STATE Hold $f_i^t$ and $f_g^t$ fixed for acquisition
        \FOR{candidate $x\in\mathcal{U}_i^t$}
            \STATE Compute $r_i^t(\cdot\mid x),r_g^t(\cdot\mid x),\pi_i^t(\cdot\mid x),\pi_g^t(\cdot\mid x)$ by Equations~\eqref{eq:latent_profiles} and \eqref{eq:predictive_distributions}
            \STATE Compute $s_{\mathrm{impl},i}^t(x)$ by Equation~\eqref{eq:ib_plugin_score}
        \ENDFOR
        \STATE Let $\widehat{\mathcal{Q}}_i^t$ be the $b$ candidates with largest scores
        \STATE Obtain labels $\{y_x:x\in\widehat{\mathcal{Q}}_i^t\}$ from the local oracle
        \STATE $\mathcal{L}_i^{t+1}\gets\mathcal{L}_i^t\cup\{(x,y_x):x\in\widehat{\mathcal{Q}}_i^t\}$
        \STATE $\mathcal{U}_i^{t+1}\gets\mathcal{U}_i^t\setminus\widehat{\mathcal{Q}}_i^t$
        \STATE Run the local update on $\mathcal{L}_i^{t+1}$ to obtain $f_i^{t+1}$
        \STATE Send the update to the server
    \ENDFOR
    \STATE Server runs the aggregation to obtain $f_g^{t+1}$
\ENDFOR
\end{algorithmic}
\end{algorithm}

\begin{figure*}[t]
	\centering
	\subfloat[MNIST]{\includegraphics[width=.325\linewidth]{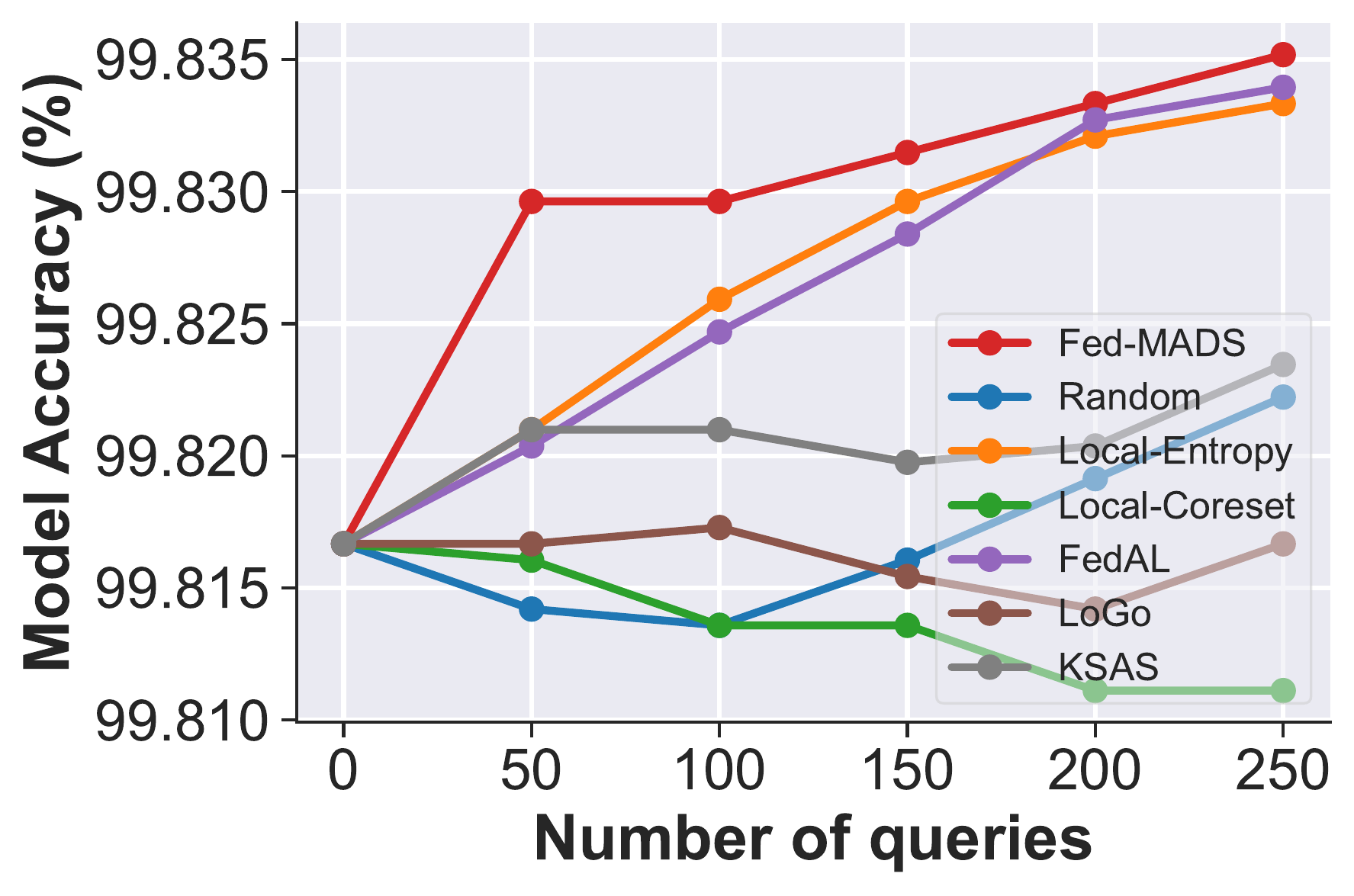}
	}
 \subfloat[MIMIC-II]{		\includegraphics[width=.325\linewidth]{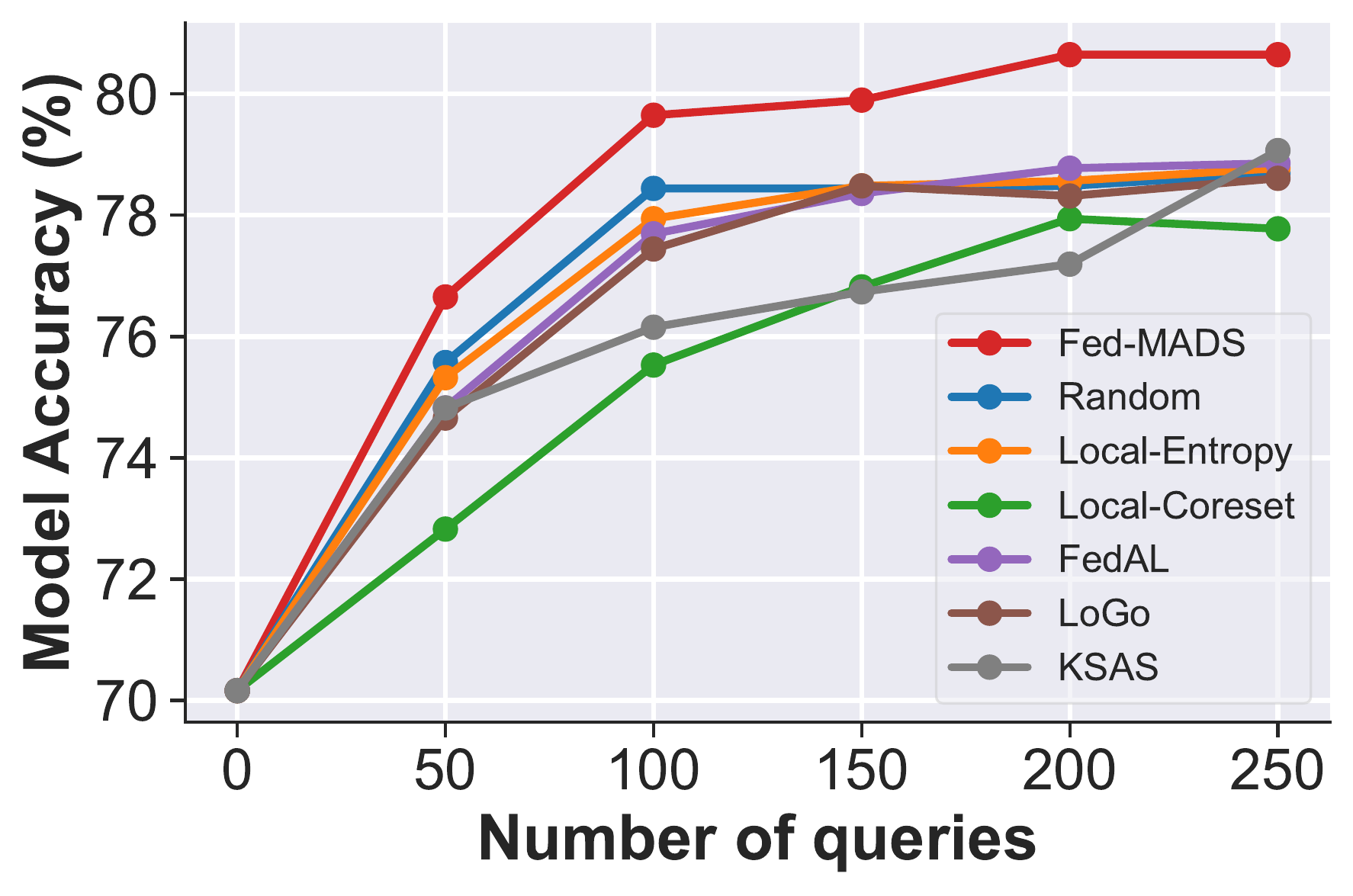}
	}    
     \subfloat[V-Dem]{\includegraphics[width=.325\linewidth]{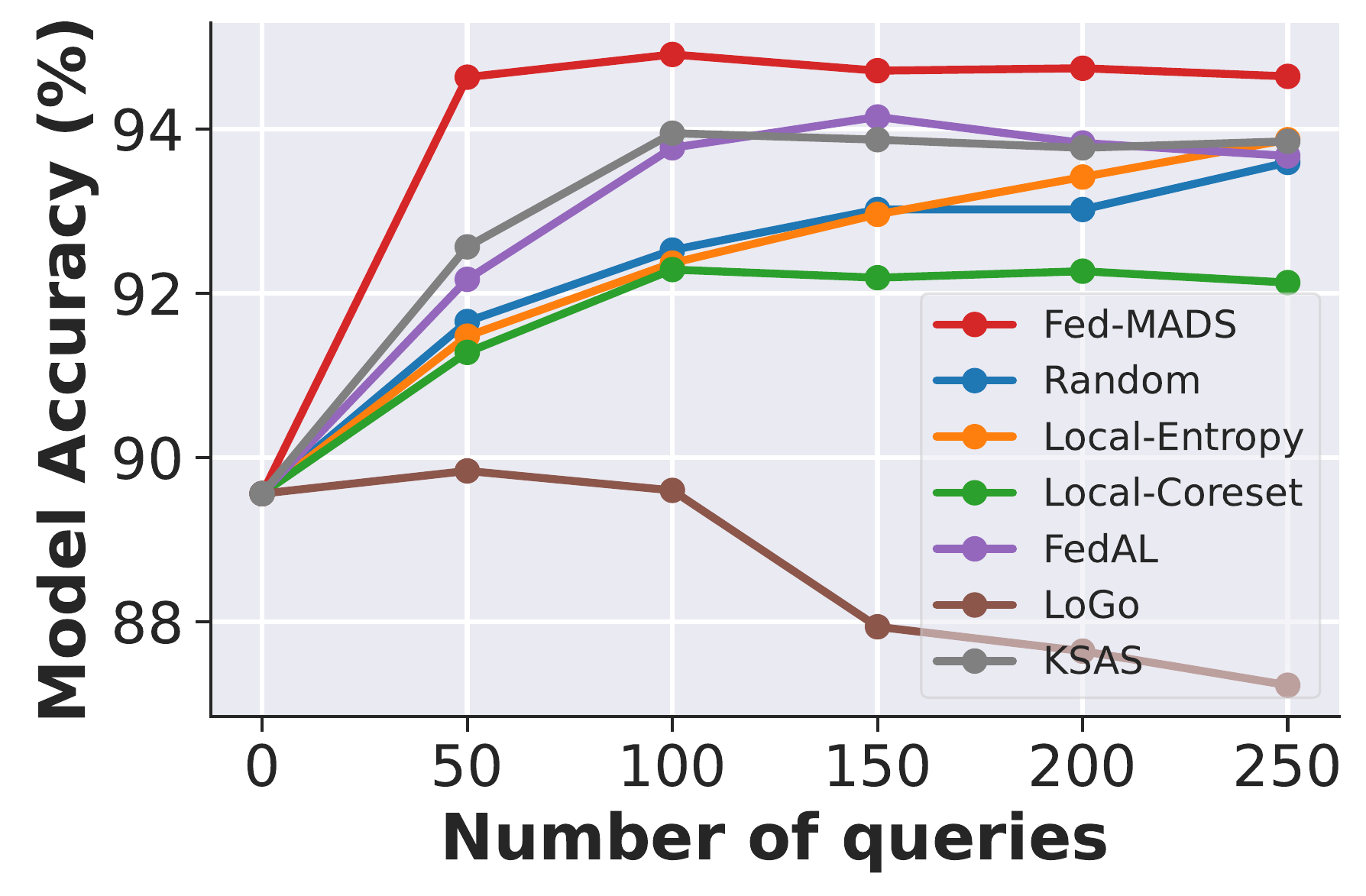}
	}\\
    \subfloat[CUB200]{\includegraphics[width=.325\linewidth]{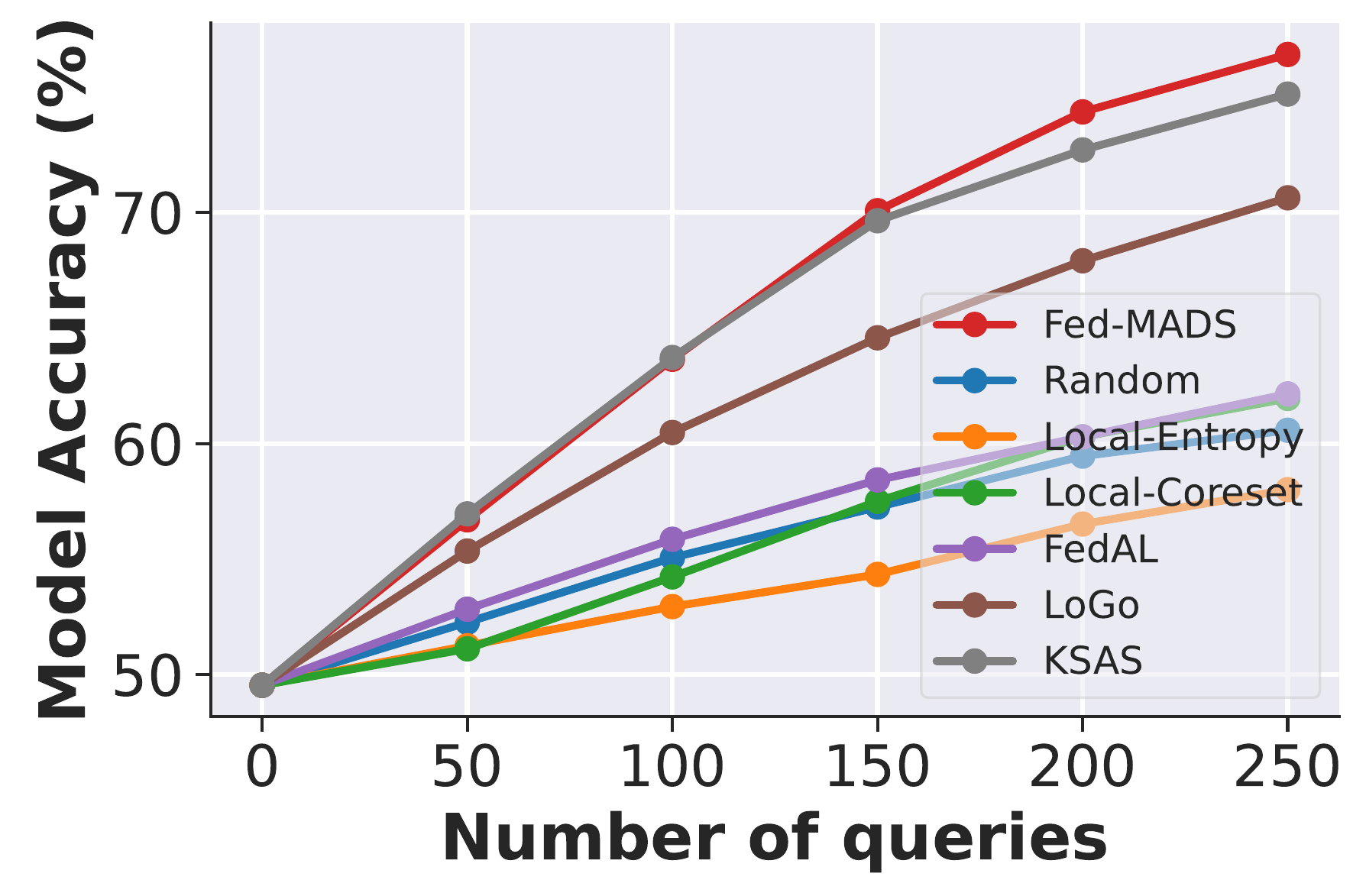}
	}
     \subfloat[Credit-Card]{\includegraphics[width=.325\linewidth]{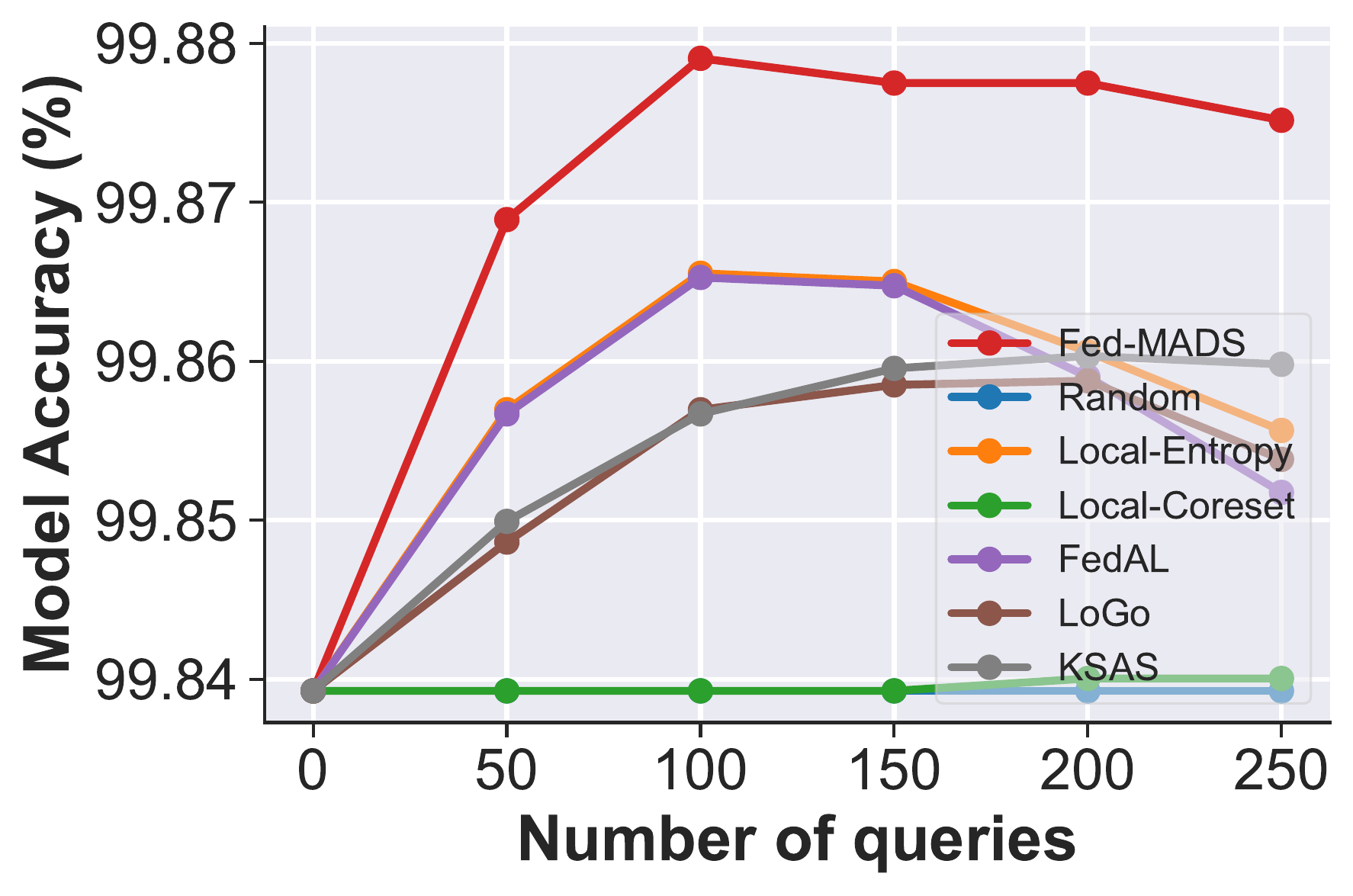}
	}
    \subfloat[Electricity]{\includegraphics[width=.325\linewidth]{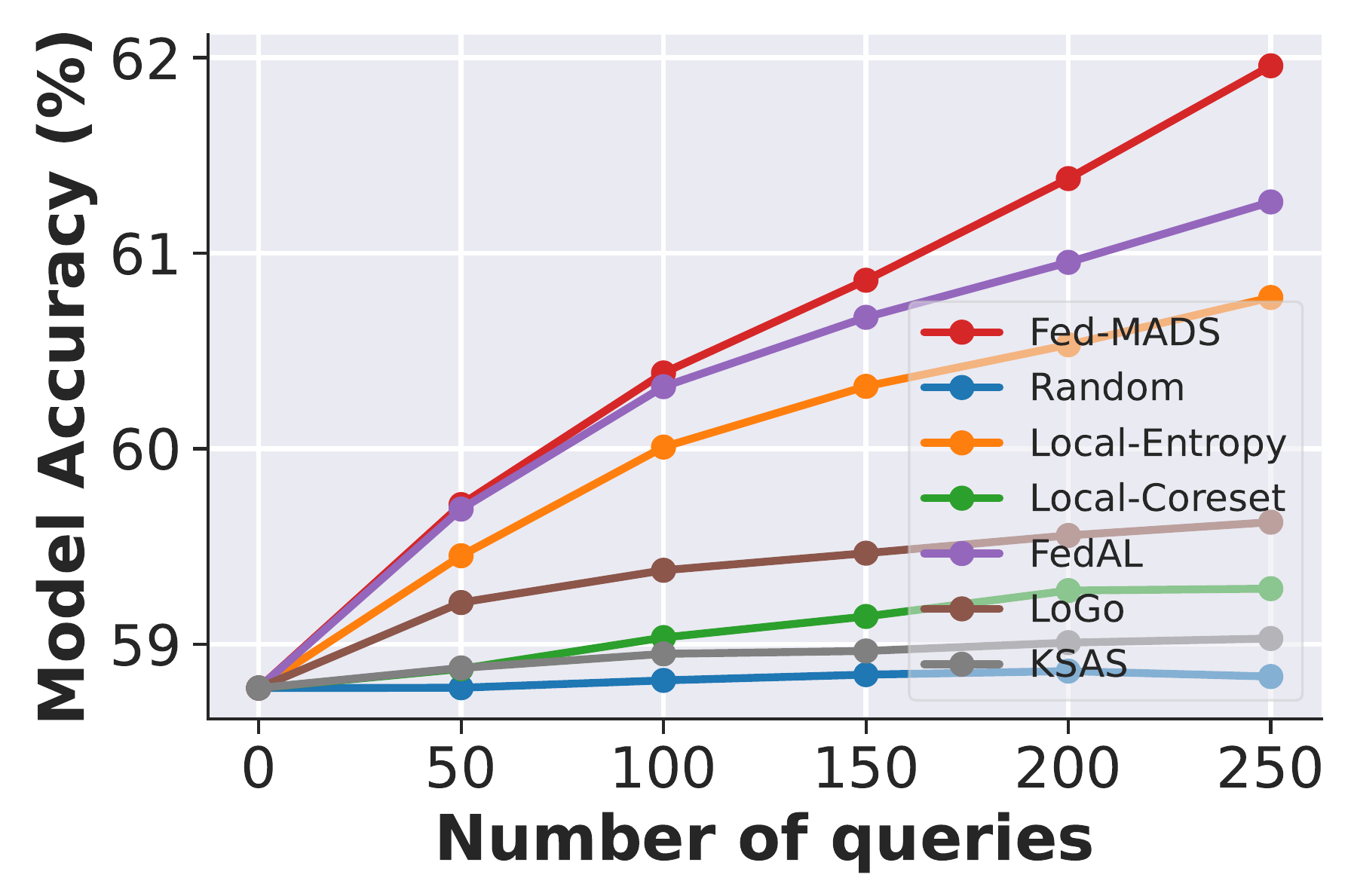}
	}
    \caption{The learning curves of compared methods on 6 benchmark datasets. The performance metric is model accuracy (\%), and query counts denote cumulative federation-wide newly acquired labels (excluding the 5\% warm-start set). (a) MNIST; (b) MIMIC-II; (c) V-Dem; (d) CUB200; (e) Credit-Card; (f) Electricity.}\label{fig:learning_curves}

\end{figure*}

\subsection{Theoretical Analysis}

The predictive term in Equation~\eqref{eq:ib_plugin_score} may alter candidate scores and, consequently, the selected batch. We therefore analyze how faithfully the implemented top-$b$ rule reproduces the batch preferred by the same dual-channel criterion when the client conditional is available.

Fix client $i$ and round $t$, and let $1\leq b<|\mathcal{U}_i^t|$ be the query budget. Define
$d_{\mathrm{lat},i}^t(x):=\KL\!\left(r_i^t(\cdot\mid x)\middle\|r_g^t(\cdot\mid x)\right)$
as the latent component of $s_{\mathrm{impl},i}^t(x)$ in Equation~\eqref{eq:ib_plugin_score}. The implemented and oracle scores use the same latent term, so the oracle conditional counterpart replaces only the predictive distribution:
\begin{equation}
s_{\star,i}^t(x)
=
d_{\mathrm{lat},i}^t(x)+
\beta H\!\left(
P_i(\cdot\mid x),
\pi_g^t(\cdot\mid x)
\right).
\label{eq:oracle_conditional_score}
\end{equation}
This is the score that the same dual-channel construction would assign if the client conditional $P_i(Y\mid X=x)$ were known instead of approximated by $\pi_i^t(\cdot\mid x)$.

To measure the approximation error, define total variation on the class space as
\[
\operatorname{TV}(u,v)
=
\frac{1}{2}\sum_{y\in\mathcal{Y}}|u(y)-v(y)|
\]
and set
\begin{equation}
\begin{aligned}
\delta_i^t(x)
&=
\operatorname{TV}\!\left(
P_i(\cdot\mid x),
\pi_i^t(\cdot\mid x)
\right),
\\
B_i^t(x)
&=
\log
\frac{
\max_{y\in\mathcal{Y}}\pi_g^t(y\mid x)
}{
\min_{y\in\mathcal{Y}}\pi_g^t(y\mid x)
}.
\end{aligned}
\label{eq:proxy_error_factors}
\end{equation}
The quantity $\delta_i^t(x)$ measures the pointwise conditional-law mismatch of the local proxy, while $B_i^t(x)$ is the range of global label surprisal. Their product gives the following uniform sensitivity radius over the client pool:
\begin{equation}
\varepsilon_i^t
=
\beta
\max_{x\in\mathcal{U}_i^t}
B_i^t(x)\delta_i^t(x).
\label{eq:uniform_plugin_error}
\end{equation}

These candidate-level quantities yield complementary guarantees for the value and membership of the selected batch. With these definitions, we state our theoretical results formally below.
\begin{theorem}
\label{thm:plugin_ranking_robustness}
Fix a client $i$ and acquisition round $t$, and suppose that $1\leq b<|\mathcal{U}_i^t|$. Let $\widehat{\mathcal{Q}}_i^t$ be any size-$b$ batch maximizing the implemented objective in Equation~\eqref{eq:batch_acquisition}. For the score $s_{\star,i}^t$ in Equation~\eqref{eq:oracle_conditional_score} and any size-$b$ subset $\mathcal{Q}\subseteq\mathcal{U}_i^t$, define the average batch value $S_{\star,i}^t(\mathcal{Q})
=
\frac{1}{b}
\sum_{x\in\mathcal{Q}}
s_{\star,i}^t(x),
$
and let $\mathcal{Q}_{\star,i}^t$ be any such subset maximizing $S_{\star,i}^t$. Let $\varepsilon_i^t$ be the uniform sensitivity radius in Equation~\eqref{eq:uniform_plugin_error}. Finally, let
$s_{i,(1)}^t\geq\cdots\geq s_{i,(|\mathcal{U}_i^t|)}^t$
be the order statistics of
$\{s_{\mathrm{impl},i}^t(x):x\in\mathcal{U}_i^t\}$,
and define the implemented boundary margin as
$\gamma_i^t=s_{i,(b)}^t-s_{i,(b+1)}^t$.
Then
\begin{equation}
0
\leq
S_{\star,i}^t(\mathcal{Q}_{\star,i}^t)
-
S_{\star,i}^t(\widehat{\mathcal{Q}}_i^t)
\leq
2\varepsilon_i^t.
\label{eq:oracle_batch_regret}
\end{equation}
Moreover, if $\gamma_i^t>2\varepsilon_i^t$, then
$\widehat{\mathcal{Q}}_i^t=\mathcal{Q}_{\star,i}^t$.
\end{theorem}

\begin{table*}[t]
\centering
\setlength{\tabcolsep}{3.5mm}{
\begin{tabular}{l|cccccc}
\hline
\multirow{2}{*}{Methods}
& \multicolumn{6}{c}{\raisebox{-0.5mm}{Datasets}}  \\ \cline{2-7}\noalign{}
  &\multicolumn{1}{c}{MNIST} & \multicolumn{1}{c}{MIMIC-II} & \multicolumn{1}{c}{V-Dem} & \multicolumn{1}{c}{CUB200} & \multicolumn{1}{c}{Credit-Card} & \multicolumn{1}{c}{Electricity} \\
  
\hline

\rowcolor{mygray} 
\multicolumn{7}{c}{Rule Accuracy} \\

\hline
\method{} & $\bm{93.0} \pm \bm{2.3}$ & $\bm{56.5} \pm \bm{6.0}$ & $\bm{89.5} \pm \bm{3.7}$ & $64.6 \pm 9.0$ & $\bm{58.6} \pm \bm{3.2}$ & $\bm{38.3} \pm \bm{5.3}$\\
Random & $90.4 \pm 0.6$ & $49.4 \pm 2.9$ & $83.1 \pm 0.6$ & $56.6 \pm 4.2$ &$49.4 \pm 2.4$ & $25.9 \pm 0.9$ \\
Local-Entropy & $84.0 \pm 4.1$ & $50.1 \pm 3.2$ & $84.7 \pm 1.3$ & $53.8 \pm 2.9$ & $55.3 \pm 2.7$ & $25.4 \pm 0.7$\\
Local-Coreset & $83.8 \pm 6.1$ & $49.9 \pm 3.1$ & $82.3 \pm 1.2$ & $55.8 \pm 4.6$ & $44.2 \pm 4.8$ & $26.4 \pm 0.3$\\
FedAL & $85.9 \pm 1.9$ & $49.6 \pm 3.6$ & $83.3 \pm 0.7$ & $56.5 \pm 4.3$ & $55.6 \pm 2.8$ & $25.9 \pm 0.5$\\
LoGo & $84.9 \pm 2.6$ & $49.0 \pm 2.6$ & $82.9 \pm 1.2$ & $61.4 \pm 7.3$ & $55.9 \pm 2.0$ & $27.8 \pm 0.8$\\
KSAS & $87.8 \pm 3.8$ & $51.4 \pm 4.0$ & $83.3 \pm 1.4$ & $\bm{65.2} \pm \bm{9.7}$ & $53.8 \pm 1.7$ & $26.6 \pm 0.8$\\
\hline

\rowcolor{mygray} 
\multicolumn{7}{c}{Rule Fidelity} \\

\hline

\method{} & $\bm{93.3} \pm \bm{2.1}$ & $\bm{74.0} \pm \bm{4.8}$ & $\bm{91.2} \pm \bm{6.6}$ & $\bm{65.5} \pm \bm{5.7}$ & $\bm{97.2} \pm \bm{6.2}$ & $\bm{35.3} \pm \bm{2.6}$\\
Random & $91.0 \pm 0.5$ & $66.3 \pm 1.8$ & $80.2 \pm 1.0$ & $63.7 \pm 3.3$ & $79.6 \pm 4.1$ & $25.5 \pm 7.8$\\
Local-Entropy & $85.3 \pm 3.4$ & $66.3 \pm 3.4$ & $86.1 \pm 4.0$ & $63.8 \pm 4.5$ & $94.4 \pm 6.4$ & $18.0 \pm 10.6$ \\
Local-Coreset & $85.3 \pm 5.2$ & $67.9 \pm 2.6$ & $83.5 \pm 3.1$ & $63.7 \pm 6.3$ & $70.3 \pm 8.3$ & $25.6 \pm 7.4$\\
FedAL & $87.5 \pm 1.5$ & $66.7 \pm 2.8$ & $83.8 \pm 3.0$ & $63.4 \pm 7.5$ & $94.4 \pm 6.4$ & $21.4 \pm 9.3$\\
LoGo & $86.0 \pm 2.3$ & $65.1 \pm 1.1$ & $84.3 \pm 3.4$ & $63.7 \pm 4.3$ & $96.3 \pm 6.1$ & $27.2 \pm 9.9$\\
KSAS & $89.0 \pm 3.5$ & $69.8 \pm 3.9$ & $84.5 \pm 3.4$ & $64.0 \pm 8.2$ & $96.3 \pm 6.1$ & $23.3 \pm 8.9$\\
\hline

\end{tabular}
}
\caption{Results of rule accuracy (\%) and rule fidelity (\%) of compared methods on 6 benchmark datasets. Mean and standard deviation across the six query checkpoints (0--250 newly acquired labels) of each learning curve are reported. The best performances are highlighted in boldface.}\label{tab:moremetrics}
\end{table*}

\begin{remark}
The regret bound shows that the batch selected by \method{} loses at most $2\varepsilon_i^t$ in average oracle conditional score even if the implemented and oracle rankings differ. Because selected and unselected scores shift by at most $\varepsilon_i^t$ each, a boundary gap exceeding $2\varepsilon_i^t$ prevents any swap across the top-$b$ cutoff, and $\varepsilon_i^t=0$ recovers an oracle-optimal batch. Acquisition sensitivity depends jointly on the local proxy error $\delta_i^t(x)$ and the global surprisal range $B_i^t(x)$, which is directly observable from the global checkpoint: nearly uniform global predictions yield a small $B_i^t(x)$ (with $B_i^t(x)=0$ at exact uniformity), whereas sharp global predictions amplify proxy error. Because the analysis applies to fixed checkpoints at round $t$, it holds regardless of the downstream XFL optimizer.
\end{remark}

Complete proofs and theoretical details appear in Appendix~\ref{app:plugin_ranking_proof} of this extended version.

The additional computational cost comes from evaluating both checkpoints on the unlabeled pool. Let $N_i^t=|\mathcal{U}_i^t|$, let $F_i$ and $F_g$ be the per-example costs of the local and global forward passes, and recall that $M$ and $C$ are the latent-profile and class dimensions. One forward pass per checkpoint produces both intermediate and predictive outputs, so pool scoring is linear in $N_i^t$ without pairwise candidate comparisons and requires $O\!\left(N_i^t(F_i+F_g+M+C)\right)$ time. Maintaining the top $b$ candidates with a heap adds $O(N_i^t\log b)$ time and $O(b)$ score storage; storing every score instead requires $O(N_i^t)$ memory. Empirically, \method{} averages $0.093$ CPU seconds per acquisition round in the runtime benchmark (Appendix~\ref{app:implementation}), falling between prediction-only baselines ($0.026$--$0.044$ s) and diversity-based methods such as Local-Coreset ($0.107$ s) and LoGo ($0.314$ s).

\section{Experiment}
\label{sec:experiments}

\subsection{Empirical Settings}

We follow the model architectures, hyperparameters, and preprocessing of LR-XFL \citep{zhang2024lr,LRXFLCode} so that all acquisition strategies share the same federated training setup.

\paragraph{FAL Settings.} The federation has $K=10$ clients. For each dataset, 70\% of the data is randomly sampled as training data and partitioned across the 10 clients into disjoint subsets, while the remaining 30\% is split equally into validation (required by LR-XFL) and test sets. Within each client, 5\% of local training data forms the initial labeled set and 95\% forms the unlabeled pool. In each round, clients receive the global model, select $b=5$ unlabeled samples ($Kb=50$ federation-wide queries per round, totaling 250 newly acquired labels across $T=5$ rounds, excluding the 5\% warm-start set) for local-oracle labeling, update their local models, and transmit updates to the server for aggregation.

\begin{figure*}[t]
    \centering
    \includegraphics[width=.32\textwidth]{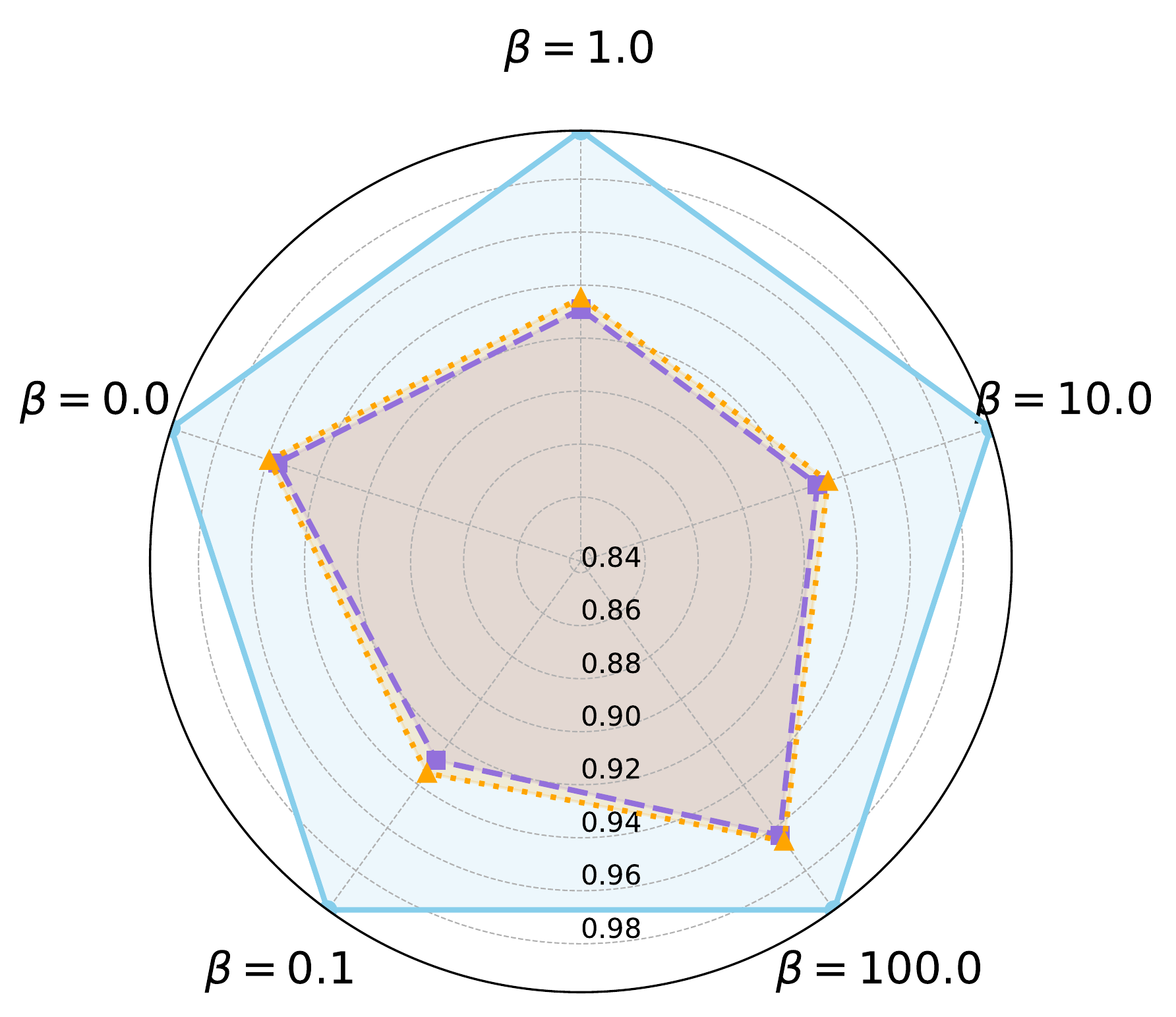}\hfill
    \includegraphics[width=.32\textwidth]{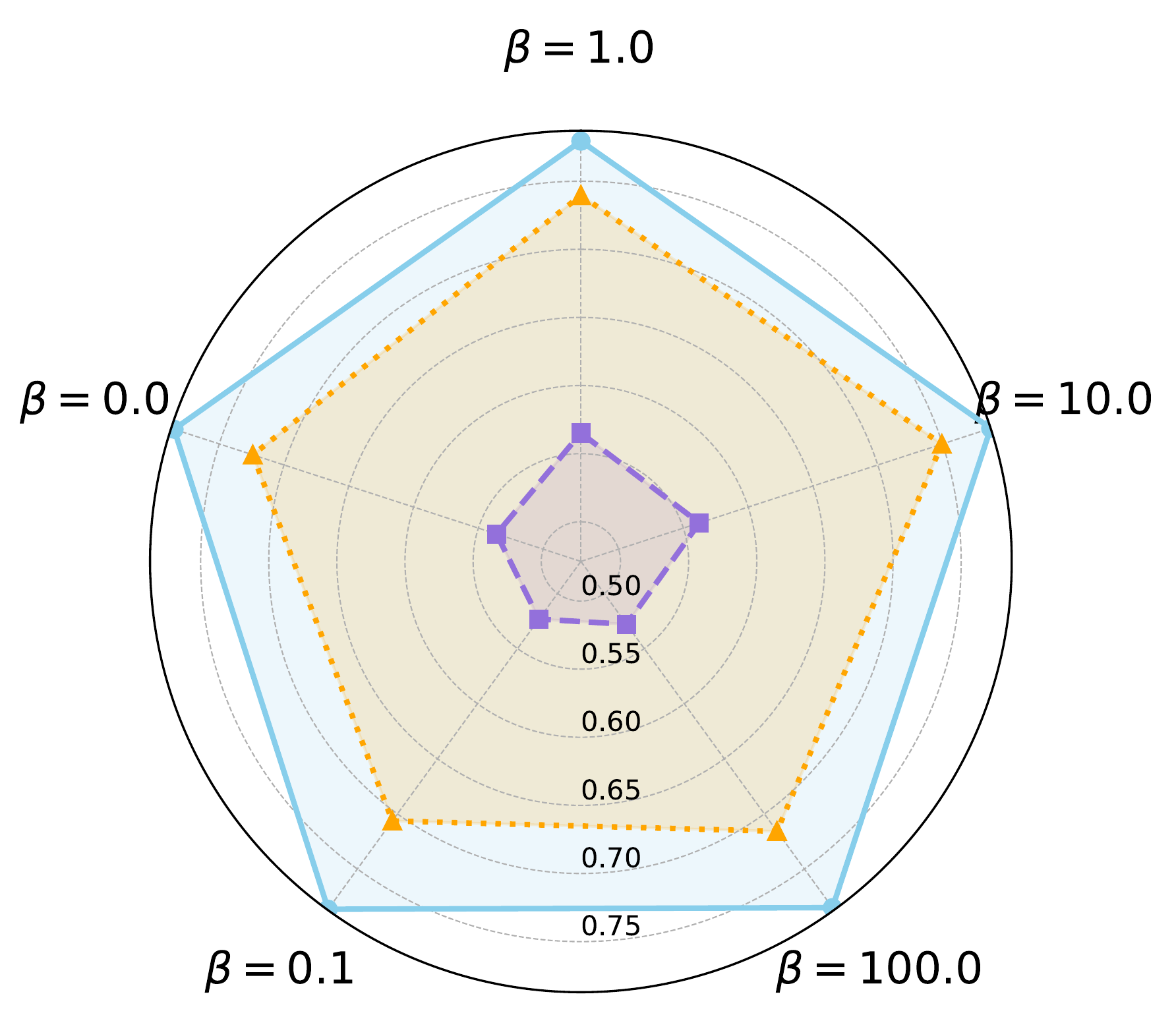}\hfill
    \includegraphics[width=.32\textwidth]{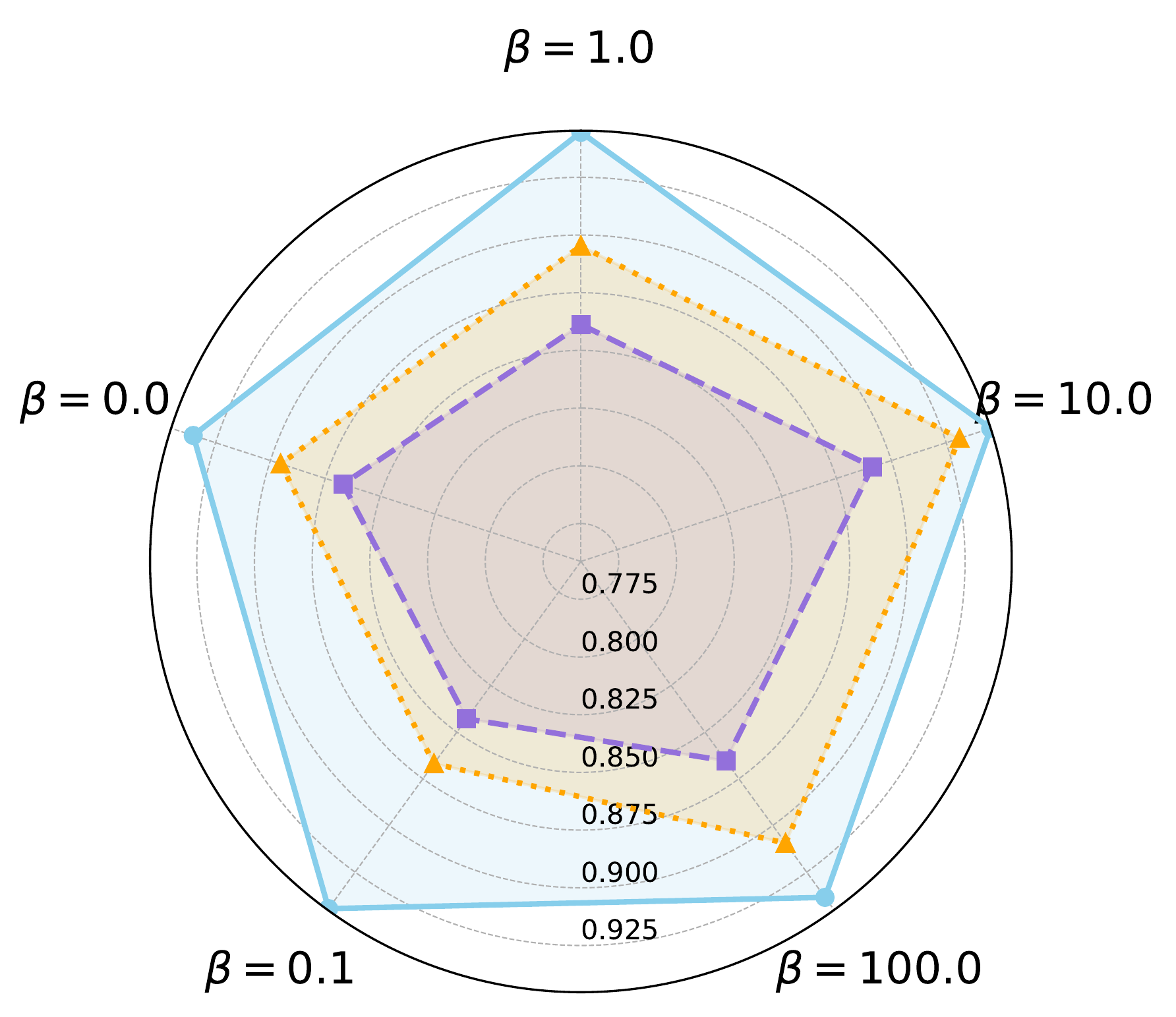}
    \caption{Sensitivity to $\beta$ on MNIST, MIMIC-II, and V-Dem (left to right). Circles with solid lines denote model accuracy, squares with dashed lines denote rule accuracy, and triangles with dotted lines denote rule fidelity; higher values are better for all three metrics. Plotted values report learning-curve checkpoint means across 0--250 added labels using dataset-specific radial scales.}
    \label{fig:sensitivity}
\end{figure*}

\paragraph{Datasets.}
We evaluate on six cross-domain benchmarks covering images, intensive-care records, socio-political indicators, fine-grained visual concepts, financial transactions, and electricity-price movement: \textbf{MNIST} (even-versus-odd classification) \citep{lecun1998gradient,zhang2024lr}, \textbf{MIMIC-II} (ICU outcome prediction) \citep{saeed2011multiparameter}, \textbf{V-Dem Country-Year} (electoral versus non-electoral democracies) \citep{vdem2022}, \textbf{CUB-200-2011} (11,788 images across 200 bird species with 312 visual attributes) \citep{wah2011caltech}, \textbf{Credit Card} (imbalanced European fraud detection) \citep{dal2015calibrating}, and \textbf{Electricity} (New South Wales price-movement prediction) \citep{gama2004learning}. All preprocessing matches LR-XFL.

\paragraph{Comparison Methods.} We compare \method{} against six baselines using their recommended hyperparameters while keeping LR-XFL model training and server aggregation identical across all strategies: \textbf{Random} (uniform sampling), \textbf{Local-Entropy} \citep{ahmed2023federated} (local predictive entropy), \textbf{Local-Coreset} \citep{sener2018active} (coreset feature coverage), \textbf{LoGo} \citep{KimBSY23} (clustering and predictive entropy), \textbf{KSAS} \citep{cao2023knowledge} (KL divergence between class-weighted local and global predictions), and \textbf{FedAL} \citep{deng2022fedal} (entropy of averaged local and global predictions). For \method{}, we select $\beta\in\{0.1,1,10,100\}$ on the validation set.

\begin{table*}[tb]
\centering
\setlength{\tabcolsep}{1.5mm}{
\begin{tabular}{llccccccc}
\toprule
Dataset & Metric & Random & L.-Entropy & L.-CoreSet & FedAL & LoGo & KSAS & FedMADS \\
\midrule
\multirow{3}{*}{V-Dem} & Accuracy & $80.2 \pm 7.3$ & $76.3 \pm 11.1$ & $73.2 \pm 10.5$ & $74.9 \pm 12.2$ & $71.3 \pm 11.7$ & $76.9 \pm 9.5$ & $\bm{81.2 \pm 6.6}$ \\
 & Rule acc. & $56.4 \pm 12.5$ & $52.6 \pm 12.4$ & $46.2 \pm 15.8$ & $51.7 \pm 13.5$ & $39.8 \pm 14.2$ & $49.8 \pm 14.6$ & $\bm{66.3 \pm 5.3}$ \\
 & Rule fid. & $56.8 \pm 14.3$ & $52.4 \pm 12.7$ & $43.2 \pm 13.7$ & $51.1 \pm 13.4$ & $36.7 \pm 12.5$ & $49.3 \pm 15.0$ & $\bm{67.0 \pm 6.9}$ \\
\midrule
\multirow{3}{*}{Credit Card} & Accuracy & $99.8 \pm 0.0$ & $99.8 \pm 0.0$ & $99.8 \pm 0.0$ & $99.8 \pm 0.0$ & $99.8 \pm 0.0$ & $99.8 \pm 0.0$ & $\bm{99.8 \pm 0.0}$ \\
 & Rule acc. & $53.2 \pm 10.5$ & $63.2 \pm 10.1$ & $59.9 \pm 9.1$ & $64.1 \pm 9.6$ & $60.7 \pm 9.2$ & $59.1 \pm 9.4$ & $\bm{65.7 \pm 11.3}$ \\
 & Rule fid. & $53.3 \pm 10.5$ & $63.3 \pm 10.1$ & $60.0 \pm 9.2$ & $64.2 \pm 9.7$ & $60.8 \pm 9.3$ & $59.2 \pm 9.4$ & $\bm{65.8 \pm 11.3}$ \\
\midrule
\multirow{3}{*}{Electricity} & Accuracy & $58.2 \pm 0.9$ & $58.4 \pm 0.8$ & $58.2 \pm 0.9$ & $58.3 \pm 0.9$ & $58.3 \pm 1.1$ & $\bm{58.4 \pm 0.6}$ & $58.4 \pm 0.6$ \\
 & Rule acc. & $50.6 \pm 2.2$ & $49.8 \pm 5.2$ & $49.6 \pm 6.6$ & $52.1 \pm 0.8$ & $50.3 \pm 4.8$ & $50.8 \pm 3.5$ & $\bm{52.1 \pm 0.9}$ \\
 & Rule fid. & $57.1 \pm 8.0$ & $56.3 \pm 8.1$ & $54.3 \pm 8.2$ & $57.1 \pm 5.5$ & $57.0 \pm 9.5$ & $56.3 \pm 5.6$ & $\bm{60.3 \pm 6.9}$ \\
\bottomrule
\end{tabular}
}
\caption{Mean learning curve performance under a Dirichlet label-skew partition. Entries are the mean $\pm$ standard deviation across 10 random seeds. Boldface marks the highest displayed mean in each metric row (ties broken by unrounded means).}
\label{tab:learning_curve_mean_label}
\end{table*}

\paragraph{Performance Metrics.}

Model accuracy is the fraction of correct test predictions. Following LR-XFL \citep{zhang2024lr} and \citet{barbiero2022entropy}, rule accuracy averages the per-class macro-$F_1$ score of extracted disjunctive-normal-form rules against ground-truth labels, and rule fidelity averages their per-class binary agreement with the global model's predictions. All three metrics evaluate the global checkpoint and aggregated rule base on the server test split at each checkpoint (0, 50, 100, 150, 200, and 250 added labels, excluding the initial 5\% warm-start set). Full definitions appear in Appendix~\ref{app:metrics} of this extended version.

\subsection{Comparison Results}

\subsubsection{Performance Comparisons under IID Setting}
Figure~\ref{fig:learning_curves} shows model-accuracy learning curves on the six benchmarks: \method{} reaches higher accuracy with fewer queries across all six datasets. Table~\ref{tab:moremetrics} reports rule accuracy and rule fidelity, where \method{} attains the highest checkpoint mean in 11 of 12 dataset-metric pairs, trailing only KSAS on CUB200 rule accuracy ($64.6\%$ vs.\ $65.2\%$). In particular, \method{} improves rule accuracy by $2.6$, $5.1$, and $4.8$ pp over the strongest baselines on MNIST ($93.0\%$), MIMIC-II ($56.5\%$), and V-Dem ($89.5\%$), and reaches $74.0\%$ and $91.2\%$ rule fidelity on MIMIC-II and V-Dem. Combining latent discrepancy with predictive cross-entropy improves both classification accuracy and extracted rule quality.

\subsubsection{Study on Hyperparameter Sensitivity}
We vary $\beta \in \{0, 0.1, 1, 10, 100\}$ on MNIST, MIMIC-II, and V-Dem, where $\beta=0$ is a latent-only ablation omitting predictive cross-entropy. In Figure~\ref{fig:sensitivity}, \method{} remains stable across $\beta$, while larger $\beta$ values generally improve rule accuracy and rule fidelity. Results at 10\%, 15\%, and 20\% initial labeled fractions (Appendix~\ref{app:initial_labels}) show that \method{} remains competitive across warm-start budgets, leading all three datasets on both rule metrics at 20\%. In addition, a 10-seed matched component-control study (Appendix~\ref{app:component_controls}) compares Latent-only, Prediction-only, and Dual-space ($\beta=0.1$) from shared splits and warm starts: on IID MNIST ($95.01\%$ warm start), six-checkpoint mean rule fidelity is $97.24\%$, $98.48\%$, and $98.74\%$, with Dual-space reaching $99.49\%$ after 50 queries and exceeding Latent-only in all 10 seeds ($+1.49$ percentage points (pp), 95\% paired $t$-interval $[0.31, 2.67]$); on IID Credit Card ($49.99\%$ warm start), mean rule fidelity is $58.32\%$, $60.82\%$, and $62.49\%$, reaching $74.98\%$ vs.\ $69.99\%$ (Prediction-only) and $64.99\%$ (Latent-only) at 250 queries ($+1.67$ pp over Prediction-only, $[-0.85, 4.18]$; $+4.16$ pp over Latent-only, $[-0.05, 8.38]$).

\subsubsection{Study on Non-IID FL Setting}
We evaluate \method{} on V-Dem, Credit Card, and Electricity under Dirichlet label skew ($\alpha=0.1$) across 10 random seeds (Table~\ref{tab:learning_curve_mean_label}). On V-Dem, \method{} achieves the highest mean on all three metrics: $81.2\%$ accuracy (vs.\ $80.2\%$ for Random), $66.3\%$ rule accuracy ($+9.9$ pp over Random), and $67.0\%$ rule fidelity ($+10.2$ pp over Random), with lower across-seed standard deviation ($5.3$ and $6.9$ pp vs.\ $12.5$--$15.8$ and $12.5$--$15.0$ pp for baselines). On Credit Card, model accuracy saturates at $99.8\%$ for every method, while \method{} attains the highest mean rule accuracy ($65.7\%$ vs.\ $64.1\%$ for FedAL) and rule fidelity ($65.8\%$ vs.\ $64.2\%$ for FedAL). On Electricity, model accuracy ($58.4\%$) and rule accuracy ($52.1\%$) match the strongest baselines, and \method{} attains the highest rule-fidelity mean ($60.3\%$ vs.\ $57.1\%$ for Random and FedAL).

\section{Conclusion}
\label{sec:conclusion}

We presented \method{}, an IB-motivated acquisition method for explainable federated active learning that combines latent KL divergence and predictive cross-entropy across local and global checkpoints without extra client-server communication. Our finite-sample analysis bounds the oracle conditional-score regret of the selected top-$b$ batch by twice a uniform sensitivity radius and gives a margin condition for exact batch recovery. Across six XFL benchmarks, \method{} improves IID model-accuracy curves, leads 11 of 12 IID rule-oriented comparisons, and attains the highest rule-fidelity means under Dirichlet label skew ($\alpha=0.1$) while scoring pools in $O(N_i^t(F_i+F_g+M+C))$ time ($0.093$ CPU seconds per round). Future work includes extending dual-space discrepancy sampling to additional explainable federated architectures and broader forms of client heterogeneity.

\section*{Acknowledgments}
The research is supported by the Ministry of Education, Singapore, under its Academic Research Fund Tier 1 (RG101/24).

\bibliography{Tang}

\clearpage
\appendix

\section{Theoretical Details for Theorem 1}
\label{app:plugin_ranking_proof}

\paragraph{Detailed Assumptions and Definitions.}
Fix a client $i$ and acquisition round $t$. The class set $\mathcal{Y}$ and candidate pool $\mathcal{U}_i^t$ are finite, the query budget satisfies $1\leq b<|\mathcal{U}_i^t|$, and $\beta\geq0$. The local and global checkpoints are held fixed while the pool is scored. Their logits are finite, so every softmax probability is strictly positive and every log loss below is finite. Let
\[
\begin{aligned}
d_{\mathrm{lat},i}^t(x)
&=\KL\!\left(r_i^t(\cdot\mid x)\middle\|r_g^t(\cdot\mid x)\right),\\
\ell_x(y)&=-\log\pi_g^t(y\mid x),\\
s_{\mathrm{impl},i}^t(x)
&=d_{\mathrm{lat},i}^t(x)
+\beta\sum_{y\in\mathcal{Y}}\pi_i^t(y\mid x)\ell_x(y),\\
s_{\star,i}^t(x)
&=d_{\mathrm{lat},i}^t(x)
+\beta\sum_{y\in\mathcal{Y}}P_i(y\mid x)\ell_x(y).
\end{aligned}
\]
Thus, the implemented and oracle scores have the same latent term and the same global log loss. Only the distribution that averages the predictive loss changes, from the local proxy $\pi_i^t(\cdot\mid x)$ to the client conditional law $P_i(\cdot\mid x)$. Define
\[
\begin{aligned}
\operatorname{TV}(u,v)
&=\frac{1}{2}\sum_{y\in\mathcal{Y}}|u(y)-v(y)|,\\
\delta_i^t(x)
&=\operatorname{TV}\!\left(P_i(\cdot\mid x),\pi_i^t(\cdot\mid x)\right),\\
B_i^t(x)
&=\max_{y\in\mathcal{Y}}\ell_x(y)-\min_{y\in\mathcal{Y}}\ell_x(y),\\
\varepsilon_i^t
&=\beta\max_{x\in\mathcal{U}_i^t}B_i^t(x)\delta_i^t(x),\\
S_{a,i}^t(\mathcal{Q})
&=\frac{1}{b}\sum_{x\in\mathcal{Q}}s_{a,i}^t(x),
\qquad a\in\{\mathrm{impl},\star\}.
\end{aligned}
\]
Let $\widehat{\mathcal{Q}}_i^t$ maximize $S_{\mathrm{impl},i}^t$ over all size-$b$ subsets of $\mathcal{U}_i^t$, and let $\mathcal{Q}_{\star,i}^t$ maximize $S_{\star,i}^t$ over the same collection. If
$s_{i,(1)}^t\geq\cdots\geq s_{i,(|\mathcal{U}_i^t|)}^t$
are the order statistics of the implemented candidate scores, write
$\gamma_i^t=s_{i,(b)}^t-s_{i,(b+1)}^t$. We first restate the theorem here for readability.

\paragraph{Theorem 1 (restated).}
Under the assumptions above, the implemented top-$b$ batch satisfies
\[
0\leq
S_{\star,i}^t(\mathcal{Q}_{\star,i}^t)
-S_{\star,i}^t(\widehat{\mathcal{Q}}_i^t)
\leq2\varepsilon_i^t.
\]
If $\gamma_i^t>2\varepsilon_i^t$, then
$\widehat{\mathcal{Q}}_i^t=\mathcal{Q}_{\star,i}^t$.

The oracle conditional score is an analytical benchmark. It assumes access to the complete conditional law $P_i(\cdot\mid x)$, whereas the annotation oracle in Algorithm~\ref{alg:fedmads} returns only the label of a candidate after selection. The benchmark therefore evaluates the predictive plug-in approximation without changing the acquisition protocol.

The two factors in $\varepsilon_i^t$ capture complementary sources of sensitivity. The discrepancy $\delta_i^t(x)$ measures pointwise error in the local conditional proxy. The oscillation $B_i^t(x)$ measures how much the global label surprisal varies across classes. If the global prediction is uniform, then $B_i^t(x)=0$, and changing the averaging distribution cannot change the predictive cross-entropy. Highly unequal global probabilities make the score more sensitive to the same proxy error. The uniform maximum covers every pool candidate, including those at the top-$b$ boundary. Because $P_i(\cdot\mid x)$ is unknown at acquisition time, $\varepsilon_i^t$ is an analytical sensitivity bound.

The batch normalization keeps $S_{\star,i}^t$ on the scale of an individual score. The radius $\varepsilon_i^t$ controls perturbation of batch value, while $\gamma_i^t$ records the implemented gap across the selection boundary. Reordering candidates wholly within the selected or unselected group does not affect membership. A tie at the boundary gives $\gamma_i^t=0$, so the value guarantee remains applicable but the exact-recovery condition cannot hold.

\begin{proof}[Proof of Theorem~\ref{thm:plugin_ranking_robustness}]
We first establish a uniform pointwise bound. For a candidate $x\in\mathcal{U}_i^t$, abbreviate
\[
p_x(y)=\pi_i^t(y\mid x),
\qquad
p_x^\star(y)=P_i(y\mid x).
\]
The latent terms cancel, and the predictive terms differ only in their averaging distributions. Hence,
\begin{equation}
s_{\mathrm{impl},i}^t(x)-s_{\star,i}^t(x)
=
\beta
\sum_{y\in\mathcal{Y}}
\left(p_x(y)-p_x^\star(y)\right)\ell_x(y).
\label{eq:exact_plugin_error}
\end{equation}
For any probability distributions $p$ and $q$ on a finite set and any real-valued function $f$ on that set, the total-variation oscillation inequality is
\[
\left|\mathbb{E}_{p}f-\mathbb{E}_{q}f\right|
\leq
\left(\max f-\min f\right)\operatorname{TV}(p,q).
\]
Applying it with $p=p_x$, $q=p_x^\star$, and $f=\ell_x$ gives
\begin{align}
\left|
s_{\mathrm{impl},i}^t(x)-s_{\star,i}^t(x)
\right|
&\leq
\beta B_i^t(x)\delta_i^t(x)
\notag\\
&\leq
\varepsilon_i^t.
\label{eq:pointwise_plugin_bound}
\end{align}

We next transfer the pointwise bound to any size-$b$ batch $\mathcal{Q}\subseteq\mathcal{U}_i^t$. The triangle inequality and Equation~\eqref{eq:pointwise_plugin_bound} give
\begin{align}
&\left|
S_{\mathrm{impl},i}^t(\mathcal{Q})
-S_{\star,i}^t(\mathcal{Q})
\right|
\notag\\
&\quad\leq
\frac{1}{b}\sum_{x\in\mathcal{Q}}
\left|s_{\mathrm{impl},i}^t(x)-s_{\star,i}^t(x)\right|
\notag\\
&\quad\leq\varepsilon_i^t.
\label{eq:batch_plugin_bound}
\end{align}
The optimality of $\widehat{\mathcal{Q}}_i^t$ under the implemented score gives
$S_{\mathrm{impl},i}^t(\widehat{\mathcal{Q}}_i^t)
\geq
S_{\mathrm{impl},i}^t(\mathcal{Q}_{\star,i}^t)$.
Combining this inequality with Equation~\eqref{eq:batch_plugin_bound},
\begin{align}
&S_{\star,i}^t(\mathcal{Q}_{\star,i}^t)
-S_{\star,i}^t(\widehat{\mathcal{Q}}_i^t)
\notag\\
&=
\left[
S_{\star,i}^t(\mathcal{Q}_{\star,i}^t)
-S_{\mathrm{impl},i}^t(\mathcal{Q}_{\star,i}^t)
\right]
\notag\\
&\quad+
\left[
S_{\mathrm{impl},i}^t(\mathcal{Q}_{\star,i}^t)
-S_{\mathrm{impl},i}^t(\widehat{\mathcal{Q}}_i^t)
\right]
\notag\\
&\quad+
\left[
S_{\mathrm{impl},i}^t(\widehat{\mathcal{Q}}_i^t)
-S_{\star,i}^t(\widehat{\mathcal{Q}}_i^t)
\right]
\notag\\
&\leq2\varepsilon_i^t.
\end{align}
The left-hand side is nonnegative by the definition of $\mathcal{Q}_{\star,i}^t$, proving Equation~\eqref{eq:oracle_batch_regret}.

It remains to prove exact recovery. Assume $\gamma_i^t>2\varepsilon_i^t$. Since $\varepsilon_i^t\geq0$, this condition implies $\gamma_i^t>0$ and removes any tie at the implemented cutoff. Every $x\in\widehat{\mathcal{Q}}_i^t$ therefore has implemented score at least $s_{i,(b)}^t$, while every $x'\in\mathcal{U}_i^t\setminus\widehat{\mathcal{Q}}_i^t$ has implemented score at most $s_{i,(b+1)}^t$. Equation~\eqref{eq:pointwise_plugin_bound} then yields
\begin{align}
s_{\star,i}^t(x)
&\geq s_{i,(b)}^t-\varepsilon_i^t
\notag\\
&>s_{i,(b+1)}^t+\varepsilon_i^t
\notag\\
&\geq s_{\star,i}^t(x').
\end{align}
Thus, every selected candidate has a strictly larger oracle conditional score than every unselected candidate, and
$\widehat{\mathcal{Q}}_i^t=\mathcal{Q}_{\star,i}^t$.
\end{proof}

\section{Experimental Details and Additional Results}

\subsection{Performance Metrics and Learning-Curve Summaries}
\label{app:metrics}

At a fixed evaluation checkpoint, let $\mathcal{T}$ be the server test set, $y(x)\in\mathcal{Y}$ the ground-truth label, and
$\widehat{y}_g(x)=\operatorname*{arg\,max}_{c\in\mathcal{Y}}\pi_g(c\mid x)$
the global model prediction. For class $c$, let $R_c(x)\in\{0,1\}$ indicate whether the aggregated rule for class $c$ fires on $x$. Larger values are preferred for model accuracy, rule accuracy, and rule fidelity.

\paragraph{Model accuracy.}
Model accuracy is the multiclass test-set agreement
\[
\operatorname{ModelAcc}
=
\frac{1}{|\mathcal{T}|}
\sum_{x\in\mathcal{T}}
\mathbf{1}\!\left\{\widehat{y}_g(x)=y(x)\right\}.
\]

\paragraph{Rule accuracy.}
The experiments use the released evaluator of LR-XFL \citep{LRXFLCode}, following the F1-based explanation accuracy of \citet{barbiero2022entropy}.
For any reference labeling $z:\mathcal{T}\to\mathcal{Y}$, let $\mathrm{TP}_c(z)$, $\mathrm{TN}_c(z)$, $\mathrm{FP}_c(z)$, and $\mathrm{FN}_c(z)$ be the one-versus-rest counts obtained by comparing a valid extracted rule $R_c(x)$ with $\mathbf{1}\{z(x)=c\}$. If extraction returns no valid rule for class $c$, the evaluator assigns zero for that class instead of applying the formulas below. When both binary labels occur, the ground-truth reference $z=y$ gives
\[
\begin{aligned}
F_{1,c}^{(+)}
&=\frac{2\mathrm{TP}_c(y)}
{2\mathrm{TP}_c(y)+\mathrm{FP}_c(y)+\mathrm{FN}_c(y)},\\
F_{1,c}^{(-)}
&=\frac{2\mathrm{TN}_c(y)}
{2\mathrm{TN}_c(y)+\mathrm{FP}_c(y)+\mathrm{FN}_c(y)}.
\end{aligned}
\]

\begin{table*}[t]
\centering
\begin{minipage}[t]{0.47\textwidth}
\centering
\footnotesize
\setlength{\tabcolsep}{3.5pt}
\renewcommand{\arraystretch}{1.04}
\begin{tabular}[t]{@{}ll@{}}
\toprule
Setting & Value \\
\midrule
Clients, $K$ & 10 \\
Acquisition rounds, $T$ & 5 \\
Queries per client per round, $b$ & 5 \\
Queries federation-wide per round, $Kb$ & 50 \\
Queries per client over all rounds, $Tb$ & 25 \\
Total federation-wide queries, $KTb$ & 250 \\
Evaluation query counts & 0, 50, 100, 150, 200, 250 \\
\bottomrule
\end{tabular}
\caption{Acquisition schedule and query accounting.}
\label{tab:query_budget}
\end{minipage}\hfill
\begin{minipage}[t]{0.51\textwidth}
\centering
\footnotesize
\setlength{\tabcolsep}{3.5pt}
\renewcommand{\arraystretch}{1.04}
\begin{tabular}[t]{@{}p{0.35\linewidth}p{0.62\linewidth}@{}}
\toprule
Setting & Value \\
\midrule
Optimizer & AdamW \\
Learning rate & $10^{-2}$ \\
Adam coefficients & $(0.9,0.999)$ \\
Numerical epsilon & $10^{-8}$ \\
Weight decay & $10^{-2}$, the PyTorch AdamW default \\
AMSGrad & Disabled \\
Learning-rate scheduler & None \\
Training batch size & Full batch of all labeled samples per client \\
Validation batch size & Full global validation set \\
Scoring batch size & 4,096 candidates (full remaining pool if smaller) \\
Gradient clipping & None configured \\
\bottomrule
\end{tabular}
\caption{Optimizer, batching, and scoring configuration.}
\label{tab:training_configuration}
\end{minipage}
\end{table*}

The reported rule accuracy averages the positive- and negative-class F1 scores for each valid rule and then averages over the $C=|\mathcal{Y}|$ classes:
\begin{equation}
\operatorname{RuleAcc}
=
\frac{1}{C}\sum_{c=1}^{C}
\frac{F_{1,c}^{(+)}+F_{1,c}^{(-)}}{2}.
\label{eq:reported_rule_accuracy}
\end{equation}
If either binary label is absent, the evaluator follows scikit-learn's inferred-label behavior and averages over the labels present in the union of the reference targets and rule predictions.

\paragraph{Rule fidelity.}
Rule fidelity replaces the ground-truth one-versus-rest target with the global model's predicted target and uses binary accuracy, matching the LR-XFL evaluator:
\begin{equation}
\operatorname{RuleFid}
=
\frac{1}{C}\sum_{c=1}^{C}
\frac{\mathrm{TP}_c(\widehat{y}_g)+\mathrm{TN}_c(\widehat{y}_g)}{|\mathcal{T}|}.
\label{eq:reported_rule_fidelity}
\end{equation}
Rule accuracy measures rule agreement with ground truth under the macro-F1 evaluator, whereas rule fidelity measures rule agreement with the global model predictions.
The evaluator tests each valid class rule independently, converts it to disjunctive normal form, and treats a proposition as satisfied when its concept value exceeds $0.5$.

\paragraph{Learning-curve summary.}
Each learning curve plots an evaluation metric against the cumulative federation-wide query count excluding the initially labeled warm-start set, so the zero-query point evaluates the warm-started model before active acquisition. With $K=10$, $T=5$, and $b=5$, the six displayed checkpoints occur at 0, 50, 100, 150, 200, and 250 newly acquired labels. For checkpoint values $M_0,\ldots,M_5$, the checkpoint mean is
\[
\overline{M}_{\mathrm{ckpt}}
=
\frac{1}{6}\sum_{j=0}^{5}M_j,
\]
where each $M_j$ evaluates the global checkpoint and aggregated rules available at that checkpoint within one trajectory. Unlike trapezoidal AUC, which assigns half weight to endpoints, $\overline{M}_{\mathrm{ckpt}}$ weights all six checkpoints equally.

\subsection{Experimental Configuration and Reproducibility}
\label{app:reproducibility}

Local training and server aggregation follow the released LR-XFL implementation \citep{LRXFLCode}; acquisition changes only the labeled set. Table~\ref{tab:query_budget} details the query schedule ($Kb=50$ federation-wide queries per round), Table~\ref{tab:training_configuration} records optimizer, batching, and scoring settings, and Table~\ref{tab:split_seeds} lists the deterministic mapping from master seeds 0--9 to base-split seeds shared across methods and conditions in both Table~\ref{tab:learning_curve_mean_label} in Section~\ref{sec:experiments} and the component-control study.

\begin{table}[tb]
\centering
\begin{tabular}{@{}rr@{\hspace{1.8em}}rr@{}}
\toprule
Master & Base-split & Master & Base-split \\
seed & seed & seed & seed \\
\midrule
0 & 200211163  & 5 & 2377023490 \\
1 & 4204588678 & 6 & 2454178600 \\
2 & 1352224102 & 7 & 996364493 \\
3 & 1543758816 & 8 & 2212146355 \\
4 & 1838602637 & 9 & 1862656755 \\
\bottomrule
\end{tabular}
\caption{Master-seed and base-split-seed mapping.}
\label{tab:split_seeds}
\end{table}

\subsection{Implementation Correspondence, Runtime, and Environment}
\label{app:implementation}

Listing~\ref{lst:score} records the score computation in the implementation's tensor convention. The call to \texttt{kl\_div} treats its second argument as the target distribution, which fixes the local-to-global direction. The coefficient \texttt{q\_coef} corresponds to $\beta$.

\begin{listing}[tb]
\begin{lstlisting}[
  language=Python,
  basicstyle=\scriptsize\ttfamily,
  numbers=none,
  xleftmargin=0.2em,
  columns=fullflexible
]
local_h = local_mid.flatten(1)
global_h = global_mid.flatten(1)
log_r_global = F.log_softmax(global_h, dim=1)
r_local = F.softmax(local_h, dim=1)
latent = F.kl_div(
    log_r_global, r_local, reduction="none"
).sum(1)

pi_local = F.softmax(local_logits, dim=1)
log_pi_global = F.log_softmax(global_logits, dim=1)
predictive = -(pi_local * log_pi_global).sum(1)
scores = latent + q_coef * predictive
\end{lstlisting}
\caption{Exact score semantics used by \method{}.}
\label{lst:score}
\end{listing}

\paragraph{Acquisition runtime.}
Table~\ref{tab:runtime} reports the recorded mean and standard deviation of CPU time per acquisition round under the software and hardware environment in Table~\ref{tab:environment} (with four identical GPUs and OS-reported storage capacities). Random selection has negligible scoring cost. Among model-based strategies, \method{} averages $0.093$ s per round, faster than Local-Coreset ($0.107$ s) and LoGo ($0.314$ s) and slower than Local-Entropy ($0.026$ s), KSAS ($0.042$ s), and FedAL ($0.044$ s).

\begin{table}[tb]
\centering
\begin{tabular}{@{}lr@{}}
\toprule
Method & CPU time per round (s) \\
\midrule
Random & $0.000528\pm0.000022$ \\
Local-Entropy & $0.026155\pm0.001887$ \\
Local-Coreset & $0.107372\pm0.009822$ \\
FedAL & $0.044409\pm0.001882$ \\
LoGo & $0.313940\pm0.007357$ \\
KSAS & $0.041868\pm0.001796$ \\
\method{} & $0.092845\pm0.004466$ \\
\bottomrule
\end{tabular}
\caption{Recorded CPU time per acquisition round. Entries are mean $\pm$ standard deviation.}
\label{tab:runtime}
\end{table}

\begin{table}[tb]
\centering
\scriptsize
\setlength{\tabcolsep}{3pt}
\renewcommand{\arraystretch}{1.04}
\begin{tabular}{@{}p{0.21\columnwidth}p{0.76\columnwidth}@{}}
\toprule
Component & Specification \\
\midrule
CPU & Intel Xeon w9-3575X (1 socket, 44 cores / 88 threads, 1 NUMA node, 4.8 GHz) \\
CPU cache & 2.1 MiB L1d, 1.4 MiB L1i, 88 MiB L2, 97.5 MiB L3 \\
Memory & 503 GiB usable RAM ($\approx$512 GiB installed); 30 GiB swap \\
GPUs & $4\times$ NVIDIA RTX 6000 Ada Generation (46,068 MiB usable each; $\approx$48 GB nominal, $\approx$192 GB total) \\
Driver / CUDA & NVIDIA Driver 560.35.05; CUDA 12.6 \\
NVMe / HDD & $2\times$ Samsung MZ1L23T8HBLA-00A07 NVMe (3.5 TiB each); $2\times$ Western Digital WUH721816ALE6L4 HDD (14.6 TiB each) \\
OS & Ubuntu 24.04.1 LTS (Linux 6.8.0-52-generic, x86-64) \\
Python / DL & Python 3.11.11; PyTorch \texttt{2.10.0+cu126}; cuDNN 9.1.0 \\
\bottomrule
\end{tabular}
\caption{Software and hardware environment used for the runtime benchmark.}
\label{tab:environment}
\end{table}

\begin{figure*}[t]
    \centering
    \includegraphics[width=.84\textwidth]{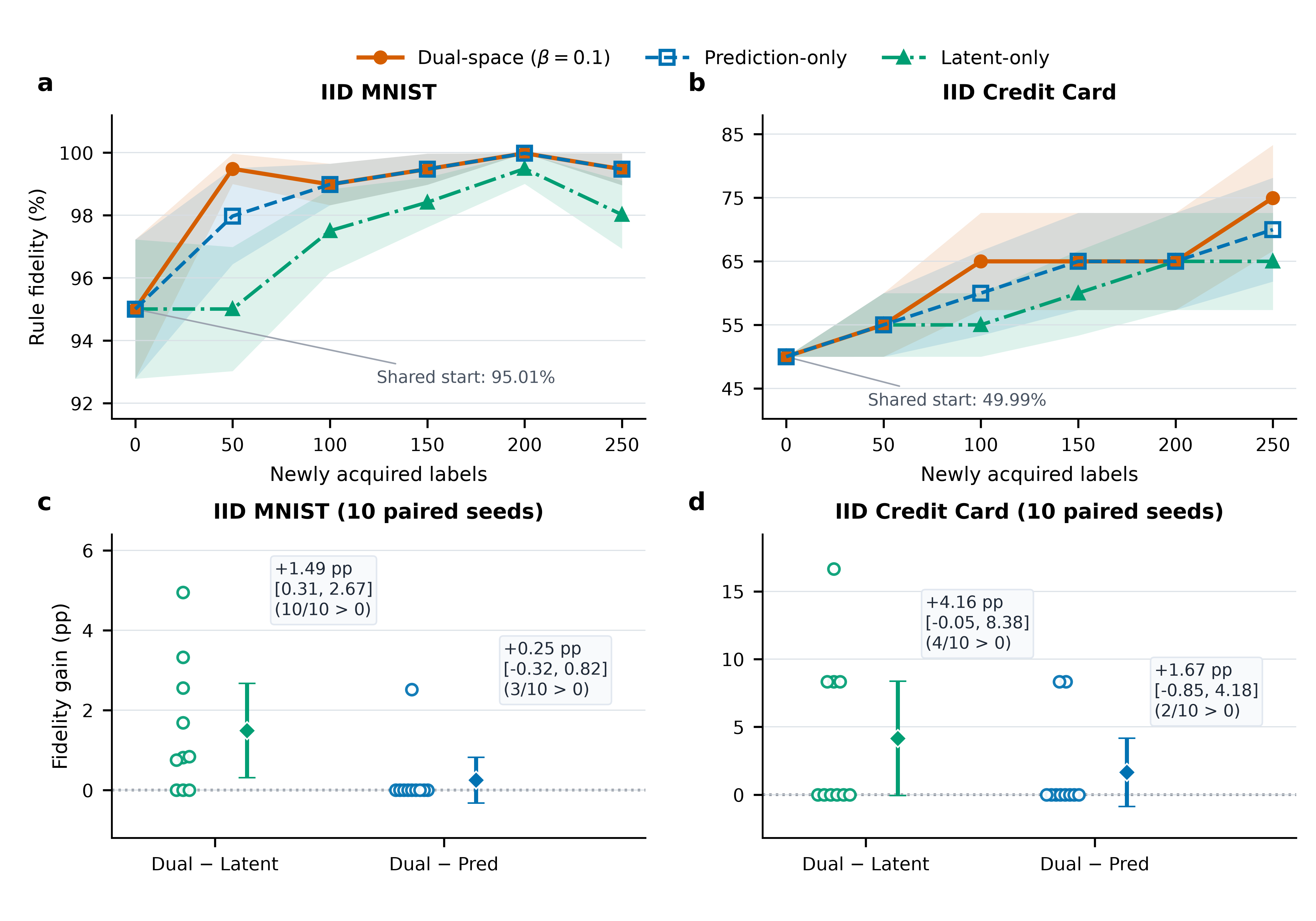}
    \caption{Matched 10-seed component controls for rule fidelity on IID MNIST and IID Credit Card ($\beta=0.1$). Panels~(a,b) show checkpoint trajectories (mean $\pm$ 1 SE across 10 paired seeds from a common warm start at 0 added labels). Panels~(c,d) show individual paired per-seed trajectory-mean differences (circles), across-seed means (diamonds), and pointwise 95\% paired $t$-intervals ($\mathrm{df}=9$).}
    \label{fig:component_controls}
\end{figure*}

\subsection{Matched Component Controls}
\label{app:component_controls}

To isolate the latent KL and predictive cross-entropy channels under identical starting conditions, we conduct a 10-seed matched component-control study (master seeds 0--9 from Table~\ref{tab:split_seeds}) comparing three acquisition criteria: (i) \textbf{Latent-only}, $\KL(r_i^t(\cdot\mid x)\|r_g^t(\cdot\mid x))$; (ii) \textbf{Prediction-only}, $H(\pi_i^t(\cdot\mid x),\pi_g^t(\cdot\mid x))$; and (iii) \textbf{Dual-space}, $\KL(r_i^t(\cdot\mid x)\|r_g^t(\cdot\mid x))+\beta H(\pi_i^t(\cdot\mid x),\pi_g^t(\cdot\mid x))$ with fixed $\beta=0.1$. Within each seed, all three methods share the 70/15/15 train/validation/test split, 5\% initially labeled pool, warm-start checkpoint, model initialization, training schedule, rule extraction, top-$b$ selection, and tie handling under $K=10$, $T=5$, and $b=5$ (evaluated at $0,50,100,150,200,250$ added labels), and follow their own acquisition trajectories thereafter. Because Prediction-only rankings are invariant to any positive scalar multiplier, evaluating Prediction-only with unit weight matches removing the latent KL term relative to Dual-space ($\beta=0.1$). The seed trajectory (the arithmetic mean across the six checkpoints) is the statistical unit of analysis.

Table~\ref{tab:component_controls} and Figure~\ref{fig:component_controls} report six-checkpoint mean rule fidelity on IID MNIST and IID Credit Card. On IID MNIST, all three controls start from a shared warm start of $95.01\%$ rule fidelity at $0$ added labels. After the first acquisition round ($50$ labels), Dual-space rises to $99.49\%$, ahead of Prediction-only ($97.98\%$) and Latent-only ($95.01\%$). Across the six checkpoints, Dual-space attains a mean of $98.74 \pm 1.88\%$ and exceeds Latent-only in $10/10$ paired seeds ($+1.49 \pm 1.65$ percentage points (pp), 95\% paired $t$-interval $[0.31, 2.67]$ pp, $\mathrm{df}=9$; per-seed differences range from $+0.0005$ to $+4.94$ pp).

\begin{table}[tb]
\centering
\footnotesize
\setlength{\tabcolsep}{3pt}
\begin{tabular}{@{}lcc@{}}
\toprule
Method & Fidelity (\%) & Dual Gain (pp, 95\% CI) \\
\midrule
\multicolumn{3}{@{}l}{\textbf{IID MNIST}} \\
Latent-only & $97.24 \pm 2.51$ & $+1.49$ $[0.31, 2.67]$ \\
Prediction-only & $98.48 \pm 1.87$ & $+0.25$ $[-0.32, 0.82]$ \\
Dual-space & $\mathbf{98.74 \pm 1.88}$ & -- \\
\midrule
\multicolumn{3}{@{}l}{\textbf{IID Credit Card}} \\
Latent-only & $58.32 \pm 14.70$ & $+4.16$ $[-0.05, 8.38]$ \\
Prediction-only & $60.82 \pm 16.22$ & $+1.67$ $[-0.85, 4.18]$ \\
Dual-space & $\mathbf{62.49 \pm 16.78}$ & -- \\
\bottomrule
\end{tabular}
\caption{Matched 10-seed component-control rule fidelity under $\beta=0.1$ on IID splits (six-checkpoint mean $\pm$ sample SD across seeds 0--9). Paired gains (Dual-space minus control) report mean and pointwise 95\% paired $t$-intervals ($\mathrm{df}=9$; paired SDs are $1.65, 0.80, 5.89, 3.51$ pp). Dual-space exceeds Latent-only in $10/10$ seeds on IID MNIST.}
\label{tab:component_controls}
\end{table}

On IID Credit Card, all three methods start from a shared warm start of $49.99\%$ rule fidelity. Dual-space reaches $64.99\%$ at $100$ added labels and $74.98\%$ at $250$ added labels, compared with $69.99\%$ for Prediction-only and $64.99\%$ for Latent-only at $250$ added labels. Across the six checkpoints, adding latent KL to Prediction-only changes mean rule fidelity from $60.82\%$ to $62.49\%$ ($+1.67 \pm 3.51$ pp, 95\% paired $t$-interval $[-0.85, 4.18]$ pp), and Dual-space minus Latent-only is $+4.16 \pm 5.89$ pp ($[-0.05, 8.38]$ pp).

\begin{figure*}[t]
    \centering
    \includegraphics[width=.92\textwidth]{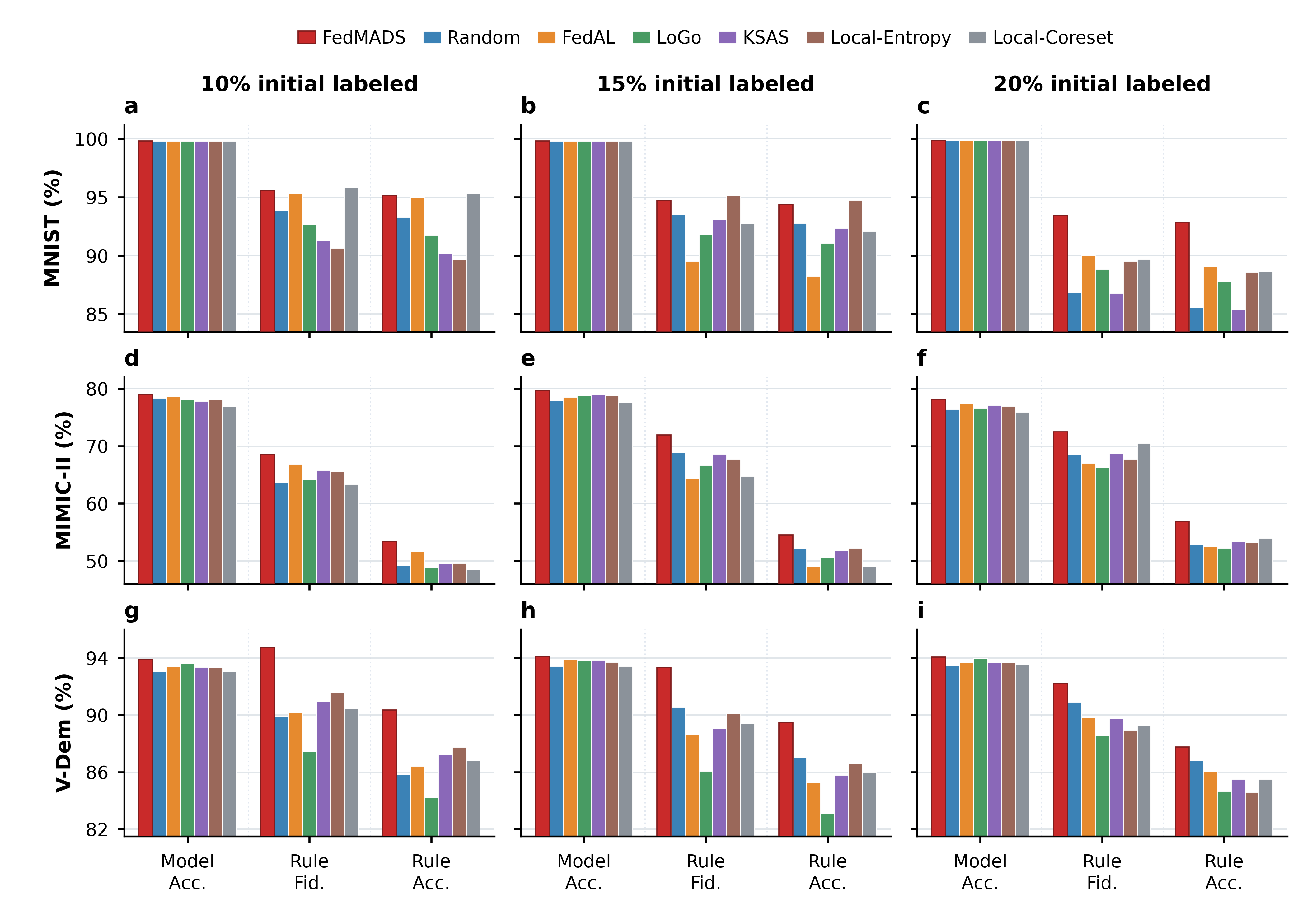}
    \caption{Six-checkpoint mean performance across initial labeled fractions on MNIST, MIMIC-II, and V-Dem. Rows~(a--c), (d--f), and (g--i) show MNIST, MIMIC-II, and V-Dem; columns correspond to 10\%, 15\%, and 20\% of each client's training partition initially labeled. Each bar reports the six-checkpoint mean from one trajectory.}
    \label{fig:initial_labels}
\end{figure*}

\newpage
\subsection{Additional Initial-Label Results}
\label{app:initial_labels}

Figure~\ref{fig:initial_labels} summarizes six-checkpoint means on MNIST, MIMIC-II, and V-Dem across model accuracy, rule fidelity, and rule accuracy when 10\%, 15\%, or 20\% of each client's training partition is initially labeled. Performance varies non-monotonically across initial labeled fractions. \method{} leads most dataset-metric pairs across the three settings and achieves the highest rule accuracy and rule fidelity on all three datasets at 20\%. On MNIST, Local-Coreset slightly exceeds \method{} on both rule metrics at 10\%, and Local-Entropy does so at 15\%.

\end{document}